\pdfoutput=1
\documentclass{article}
\usepackage{microtype}
\usepackage{graphicx}
\usepackage{booktabs}
\usepackage{hyperref}

\usepackage[preprint]{icml2027}
\usepackage{amsmath,amssymb,mathtools,amsthm}
\usepackage{pgfplots}
\usepackage{pgfplotstable}
\usepackage{balance}
\pgfplotsset{compat=1.18}
\definecolor{ink}{HTML}{253544}
\definecolor{two}{HTML}{B64B19}
\definecolor{three}{HTML}{006B78}
\pgfplotsset{paper/.style={axis lines=left,axis line style={black!50},
    tick style={black!55},tick align=outside,major tick length=2pt,
    tick label style={font=\footnotesize,text=ink},
    label style={font=\small,text=ink},
    legend style={font=\footnotesize,draw=none,fill=none,text=ink},
    ymajorgrids,grid style={black!11},scaled ticks=false}}
\newcommand{\KL}{\operatorname{KL}}
\newcommand{\Normal}{\mathcal{N}}
\newcommand{\E}{\mathbb{E}}
\newcommand{\R}{\mathbb{R}}
\newcommand{\given}{\,\vert\,}
\newcommand{\Dscore}{D_{\mathrm{eval}}}
\newcommand{\qcore}{q^{\mathrm{core}}}
\newcommand{\rh}{\widehat\rho}
\theoremstyle{definition}
\newtheorem{proposition}{Proposition}
\newtheorem{corollary}{Corollary}
\icmltitlerunning{Following the Ridge Is Not Enough}

\makeatletter\gdef\icmlcorrespondingauthor@text{Rodrigo Pereira David}\makeatother
\hypersetup{pdftitle={Following the Ridge Is Not Enough: Section-Wise Errors of Laplace Approximations in Bayesian Neural Networks},pdfauthor={Rodrigo Pereira David},pdfsubject={},pdfkeywords={Bayesian neural networks, Laplace approximation, posterior diagnostics}}
\begin{document}
\twocolumn[
\icmltitle{Following the Ridge Is Not Enough:\texorpdfstring{\\}{ }Section-Wise Errors of Laplace Approximations in Bayesian Neural Networks}
\begin{icmlauthorlist}
\icmlauthor{Rodrigo Pereira David}{inmetro}
\end{icmlauthorlist}
\icmlaffiliation{inmetro}{National Institute of Metrology, Technology and Quality (Inmetro)}
\icmlkeywords{Bayesian neural networks, Laplace approximation, posterior diagnostics, conditional mixtures, numerical integration}
\vskip 0.3in
]
\printAffiliationsAndNotice{}

\begin{abstract}
Riemannian Laplace approximations follow a curved posterior ridge by moving Gaussian draws along geodesics. Is that enough? We study two small regression networks whose posteriors we can integrate numerically. In classical Laplace, parallel sections of the posterior have centers on a straight line and a common width. Even when quadrature supplies each section's mass, mean and covariance, one Gaussian per section met our posterior criterion on only nine of 24 targets. With up to three components per section all 24 passed, though predictive checks could not tell two components from three. In a continuous density built from three-component fits, Adaptive Tubular Laplace (ATL), errors within sections made up a median of $99.6\%$ of the remaining KL. In a second network, no fitted Euclidean or Riemannian Gaussian met the predictive criterion on any of eight datasets, while ATL met it on seven. A global Gaussian mixture met both criteria on 15 of 16 datasets and ATL on 13, with about $0.1\%$ of ATL's target evaluations; in the first network it needed about four times as many. In both networks Gaussians failed on most targets, by sections or globally, while mixtures passed. The Gaussian marginals along the ridge that we tested, Laplace's included, already exceeded the tolerance on every first-network target we checked, so better sections alone could not fix them.
\end{abstract}

\section{Introduction}
\label{sec:intro}

Many settings of a neural network's parameters can give nearly identical predictions at the training inputs. If these settings trace a curved ridge of high posterior density, a Gaussian centered at one mode may miss much of it. Riemannian Laplace transports Gaussian perturbations along geodesics to follow the curvature \citep{bergamin2023,yu2024}.

Following the ridge leaves open how much of the error lies along the ridge and how much across it. In a scalar regression model, Riemannian Laplace with a prescribed Fisher metric (RLA-F) recovers the exact Gaussian law of the intercept given the slope. The error lies entirely in the slope distribution \citep{davidGeometry}. In a small network, changing only the weights along a trajectory reduced predictive error outside the training range by a factor of over 200 at high precision \citep[Section~7.3]{davidGeometry}.

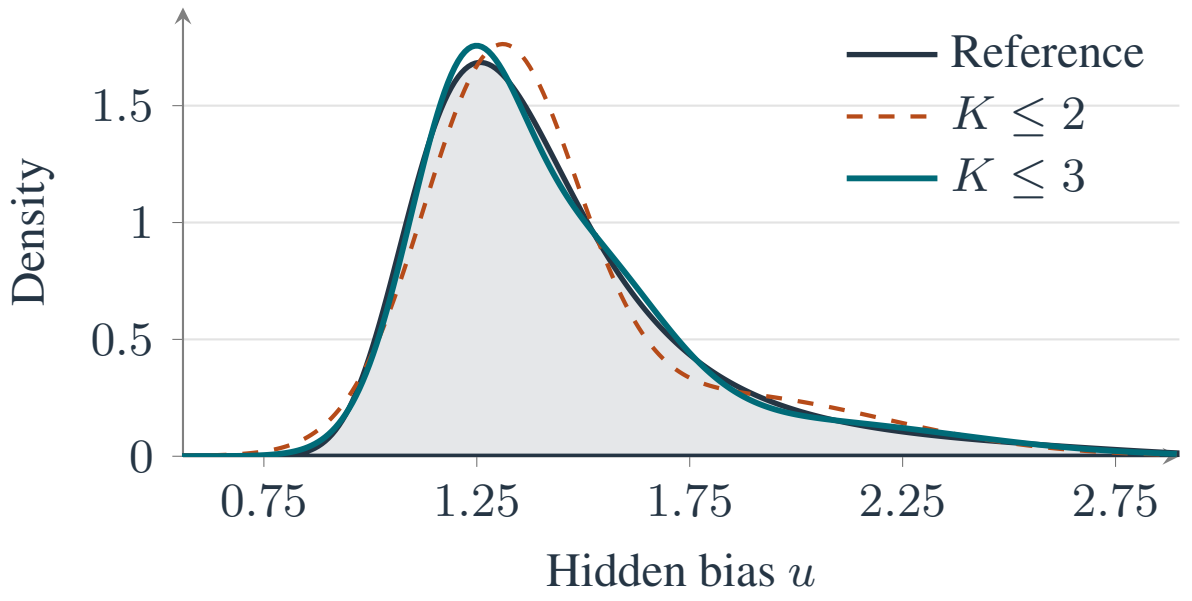
\begin{figure}[t]
\centering
\begin{tikzpicture}
\begin{axis}[paper,width=.99\columnwidth,height=4.55cm,
    xmin=.56,xmax=2.9,ymin=0,ymax=1.92,
    xtick={.75,1.25,1.75,2.25,2.75},ytick={0,.5,1,1.5},
    ylabel={Density},xlabel={Hidden bias $u$},
    legend cell align=left,legend style={at={(.993,.99)},anchor=north east},
    /pgf/number format/1000 sep={}]
\addplot[draw=ink,fill=ink!12,line width=1pt] table[x=u,y=ref]{figures/slice.dat} \closedcycle;
\addlegendentry{Reference}
\addplot[two,thick,dashed] table[x=u,y=two]{figures/slice.dat};
\addlegendentry{$K\leq 2$}
\addplot[three,line width=1.1pt] table[x=u,y=three]{figures/slice.dat};
\addlegendentry{$K\leq 3$}
\end{axis}
\end{tikzpicture}
\caption{Distribution of a hidden bias $u$ at a fixed weight $w$. The two-component fit puts too little mass near $1.1$ and too much near $1.4$. A third component improves the fit to this single peak.}
\label{fig:slice}
\end{figure}

Suppose we know the mass of every thin slice across the ridge. Classical Laplace gives every parallel section the same covariance and places their centers on a straight line. Giving each section its own mean and covariance lets the centers follow a curve, but each section is still Gaussian, and even a two-component mixture can miss part of a single peak (Figure~\ref{fig:slice}).

Tubular Low-Rank Laplace perturbs points along a trajectory \citep{david2026trl}. Here we build a sectional density, \emph{Adaptive Tubular Laplace} (ATL), that integrates across each section to find its mass and fits a Gaussian mixture within it. We use ATL mainly as a measuring instrument. The KL chain rule separates errors in section mass from errors within sections, and Gaussian moment matching separates center and width from shape.

Both networks are small on purpose. Their output layer integrates out in closed form, so a numerical reference gives the posterior of every parameter and the forward KL of any approximation. Samples from large networks can rank approximations \citep{izmailov2021hmc} but not give this KL. We release the datasets, their references and the evaluation code.

\section{Related Work}
\label{sec:related}

\paragraph{Geometry and prediction.}
Laplace methods use local curvature \citep{mackay1992,daxberger2021}. ELLA and VaLLA make linearized predictions more tractable \citep{deng2022ella,ortega2024valla}. Inference in a subspace \citep{izmailov2020subspace} and geodesic transport \citep{bergamin2023,yu2024} use the geometry of the loss to guide parameter draws. Since different parameter laws can give similar predictions \citep{foong2020}, we measure both discrepancies.

\paragraph{Singularity and symmetry.}
Neural networks are singular models \citep{watanabe2009,wei2023singular}, and along non-identifiable directions their posterior keeps the prior \citep{rugamer2026epistemic}; Appendix~\ref{app:related} covers more related work.

\paragraph{What does a component represent?}
A mixture can fit the entire posterior \citep{west1993,miller2017,arenz2020}. \citet{bornkamp2011} fits successive Laplace approximations to residuals. \citet{eschenhagen2021mixtures} combine local fits from independently trained networks. In ATL, a component describes variation within one section, drawing on conditional mixture models \citep{bishop1994,ghahramani1993,norets2010,uria2013}.

\paragraph{Integration and sampling.}
Nested approximations combine conditional fits with quadrature \citep{rue2009,stringer2023,bilodeau2024}. Triangular transports exploit conditional structure \citep{marzouk2017,dolgov2020,cuidolgov2022,baptista2024maps}. Closest to ATL, \citet{sharp2026transport} fit a Knothe--Rosenblatt map by forward KL with importance-weighted quadrature and polynomial conditionals. ATL's conditionals are Gaussian mixtures and its marginal comes from direct integration, so we can hold the marginal fixed and vary only the conditional capacity.

\section{From Classical Laplace to Tubular Approximations}
\label{sec:representation}

\subsection{Classical Laplace in parallel sections}

\begin{figure}[t]
\centering
\begin{tikzpicture}[x=1.54cm,y=1.54cm,font=\small,>=stealth]
\definecolor{longaxis}{HTML}{1959AD}
\definecolor{centers}{HTML}{006655}
\begin{scope}
\clip (-1.12,-.60) rectangle (3.85,2.18);
\foreach \rad/\shade in {2.30/8,1.85/15,1.40/24,.98/33,.55/43}{
  \path[fill=centers!\shade,draw=centers!44,line width=.25pt]
    plot[domain=0:360,samples=151,variable=\t]
    ({1.8*\rad*cos(\t)},{.225*(1.8*\rad*cos(\t))^2+.39*\rad*sin(\t)}) -- cycle;
}
\foreach \s in {-.8,1,3}{
 \draw[ink!44,densely dashed,thin] (\s,-.53) -- (\s,2.08);
}
\draw[centers,line width=1.15pt] plot[domain=-1.12:3.17,samples=81] (\x,{.225*\x*\x});
\end{scope}
\draw[ink!80,->] (-1.12,0)--(3.88,0) node[right,inner sep=1pt] {$s$};
\draw[ink!80,->] (0,-.56)--(0,2.24) node[above,inner sep=1pt] {$z$};
\draw[two,dashed,line width=.7pt] (2,-.52)--(2,2.13)
 node[above,inner sep=1pt] {Section $s=s_0$};
\draw[two!80,densely dotted] (0,1.50) node[left,text=two] {$z_0$}--(2,1.50);
\draw[ink,thick,dashed] (1.64,1.30)--(2.63,.2) node[right,inner sep=1.5pt] {Normal};
\draw[ink,thin] (1.82,0)--(1.82,.18)--(2,.18);
\draw[longaxis,->,line width=1.25pt] (0,0)--(2,0);
\draw[two,->,line width=1.25pt] (2,0)--(2,1.5);
\fill[ink] (0,0) circle(1.5pt) node[below left,inner sep=2pt] {$\hat\theta$};
\node[longaxis,below] at (2,0) [fill=white,inner sep=1.8pt] {$s_0$};
\node[longaxis,fill=white,inner sep=1pt] at (1,-.28) {$es_0$};
\node[two,left,inner sep=2pt] at (2,.43) {$Bz_0$};
\filldraw[fill=centers,draw=white,line width=.5pt] (2,.9) circle(2.15pt);
\node[centers,anchor=east,inner sep=2pt] at (1.92,.97) {$\gamma(s_0)$};
\node[centers,right,inner sep=1pt] at (3.19,1.99) {$\gamma(s)$};
\filldraw[fill=ink,draw=white,line width=.5pt] (2,1.50) circle(2.15pt);
\node[ink,anchor=south east,inner sep=2pt] at (1.96,1.53) {$\theta=F(s_0,z_0)$};
\end{tikzpicture}
\caption{Parallel sections in two dimensions. Starting at $\hat\theta$, move by $es_0$ along the horizontal axis and by $Bz_0$ within the selected section. The green curve joins the conditional means. Its normal at $\gamma(s_0)$ is oblique, while the section stays vertical. Shading shows an illustrative posterior density.}
\label{fig:coordinates}
\end{figure}
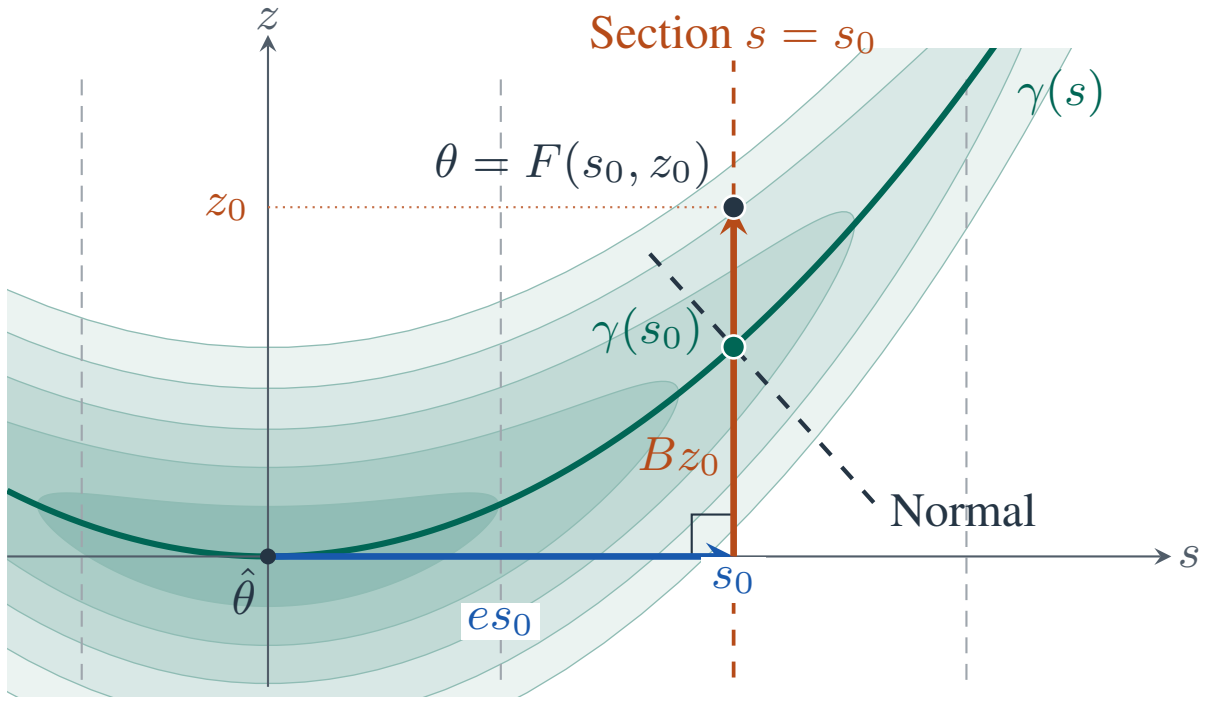

Write $\theta=F(s,z)$. Fixing $s$ selects a section. Varying $z\in\R^d$ moves the point within it. Figure~\ref{fig:coordinates} illustrates the parallel sections used below. For a smooth change of coordinates invertible up to null sets, an unnormalized posterior $\widetilde\pi$ becomes
\begin{equation}
 \widetilde p(s,z)=\widetilde\pi(F(s,z))\,|\det DF(s,z)|.
 \label{eq:transformed}
\end{equation}
Integration gives the mass per unit $s$ and the conditional law,
\begin{equation}
 M(s)=\int\widetilde p(s,z)\,dz,\quad
 p(z\given s)=\widetilde p(s,z)/M(s).
 \label{eq:section}
\end{equation}
Thus $\pi(s,z)=\rho(s)p(z\given s)$ with $\rho=M/\int M$.

\begin{proposition}[Recovery of classical Laplace]
\label{prop:laplace}
Let $U=-\log\widetilde\pi$ be $C^2$ near an interior mode $\hat\theta$, with $H=\nabla^2 U(\hat\theta)\succ0$. For any orthogonal $Q=[e\ B]$, set $\theta=\hat\theta+es+Bz$ and write
\[
 Q^\top H Q=\begin{pmatrix}a&b^\top\\ b&C\end{pmatrix},
 \quad \lambda=a-b^\top C^{-1}b.
\]
Applying Eq.~\eqref{eq:section} to the Gaussian kernel from the quadratic expansion of $U$ on the full space gives
\[
 S\sim\Normal(0,\lambda^{-1}),\quad
 Z\given S=s\sim\Normal(-C^{-1}bs,C^{-1}).
\]
Their joint law in the original coordinates is $\Normal(\hat\theta,H^{-1})$.
\end{proposition}

\begin{corollary}[Linearity of the conditional mean]
\label{cor:linear}
In these centered coordinates $\mu_L(s)=-C^{-1}bs$. The conditional covariance is constant and the centers lie on the line
\[
 \gamma_L(s)=\hat\theta+(e-BC^{-1}b)s.
\]
\end{corollary}

At fixed $s$, differentiating the quadratic energy with respect to $z$ gives $Cz+bs$. Its zero is the center of the conditional Gaussian. The cross term $s b^\top z$ can tilt the line away from $e$, but the slope $-C^{-1}b$ is the same at every $s$. Appendix~\ref{app:classical} gives both proofs.

\subsection{Letting the center and width vary}

Keep the axes fixed and fit a Gaussian with mean $\mu(s)$ and covariance $\Sigma(s)$ to each section. Its center in the original coordinates is
\[
 \gamma(s)=\hat\theta+es+B\mu(s).
\]
Suppose we estimate $\mu$ at a sequence of points $s_i$ and interpolate linearly. The slope on each interval is
\[
 d_i=\frac{\mu(s_{i+1})-\mu(s_i)}{s_{i+1}-s_i}.
\]
Classical Laplace fixes every slope at $-C^{-1}b$. ATL lets the slopes and covariances vary, so even one Gaussian per section can trace a curved path.

Since $B^\top e=0$, each section is perpendicular to the axis $e$ (Figure~\ref{fig:coordinates}). Wherever the curve is differentiable, $B^\top\gamma'(s)=\mu'(s)$. The section is therefore normal to the curve only where $\mu'(s)=0$.

\subsection{Conditional Gaussian mixtures}
\label{sec:globalmix}

A varying width cannot describe a skewed profile. We therefore fit a normalized marginal $\rh$ and allow up to $K$ components within a section,
\begin{align}
 \qcore_K(s,z)&=\rh(s)g_K(z\given s),\label{eq:generalcore}\\
 g_K(z\given s)&=\sum_{j=1}^K\omega_j(s)
 \Normal\big(z;\mu_j(s),\Sigma_j(s)\big).
 \label{eq:generalmixture}
\end{align}
Weights are nonnegative and sum to one. Active covariances are positive definite. On restricted domains we normalize each component there.

A global Gaussian mixture also has conditional mixtures. Each component has an affine conditional mean and fixed covariance, although changing weights can bend the mixture mean. ATL fits these functions locally (Appendix~\ref{app:global}).

\subsection{Which part of the fit accounts for the error?}

For $q_K=r(s)h_K(z\given s)$, the chain rule gives
\begin{align}
 \KL(\pi\|q_K)
 &=\KL(\rho\|r) \notag\\
 &\quad+\E_{\rho}\KL\big(p(\cdot\given s)\|h_K(\cdot\given s)\big).
 \label{eq:chain}
\end{align}
Two fits sharing $r$ incur exactly the same longitudinal error. Subtracting their finite KLs isolates the change in conditional error, even when $r$ is approximate.

How well can a single Gaussian do? For a conditional $p_s$ with finite mean $\mu$ and nonsingular covariance $C$, let $G_s=\Normal(\mu,C)$. For any nonsingular Gaussian $G$ and finite divergences,
\begin{equation}
 \KL(p_s\|G)=\KL(p_s\|G_s)+\KL(G_s\|G).
 \label{eq:gaussianprojection}
\end{equation}
The log ratio of two Gaussian densities is quadratic, so its expectations under $p_s$ and $G_s$ agree. Matching moments removes the second term. The first measures the error that remains even when the center and covariance are correct (Appendix~\ref{app:gaussian}). We measure this residual before testing richer fits.

With mixtures, the infimum of the conditional KL cannot increase as we allow more components. The fitted error can still increase if neighboring fits interpolate poorly. We examine this effect in Section~\ref{sec:loss}.

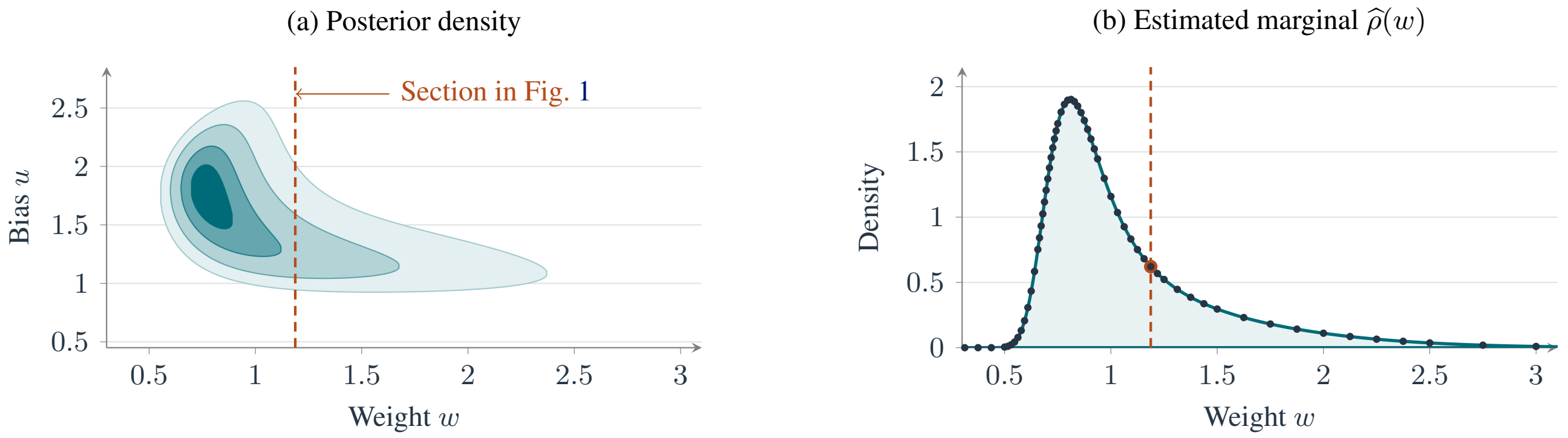
\begin{figure*}[t]
\centering
\begin{tikzpicture}
\begin{axis}[paper,width=.98\columnwidth,height=4.65cm,
   xmin=.3,xmax=3.1,ymin=.45,ymax=2.85,
   xtick={.5,1,1.5,2,2.5,3},ytick={.5,1,1.5,2,2.5},
   xlabel={Weight $w$},ylabel={Bias $u$},
   title={(a) Posterior density},title style={font=\small}]
\addplot[draw=three!35,fill=three!11,thin] table[x=w,y=u]{figures/level5.dat};
\addplot[draw=three!60,fill=three!30,thin] table[x=w,y=u]{figures/level20.dat};
\addplot[draw=three!85,fill=three!60,thin] table[x=w,y=u]{figures/level50.dat};
\addplot[draw=three,fill=three,thin] table[x=w,y=u]{figures/level80.dat};
\draw[two,thick,densely dashed] (axis cs:1.1875,.45) -- (axis cs:1.1875,2.85);
\draw[two,thin,<-] (axis cs:1.19,2.62)--(axis cs:1.63,2.62) node[anchor=west,font=\footnotesize] {Section in Fig.~\ref{fig:slice}};
\end{axis}
\end{tikzpicture}\hfill
\begin{tikzpicture}
\begin{axis}[paper,width=.98\columnwidth,height=4.65cm,
   xmin=.3,xmax=3.1,ymin=0,ymax=2.15,
   xtick={.5,1,1.5,2,2.5,3},ytick={0,.5,1,1.5,2},
   xlabel={Weight $w$},ylabel={Density},
   title={(b) Estimated marginal $\rh(w)$},title style={font=\small}]
\addplot[draw=three,fill=three!9,line width=1pt] table[x=w,y=density]{figures/rho.dat} \closedcycle;
\addplot[ink,only marks,mark=*,mark size=.95pt] table[x=w,y=density]{figures/nodes.dat};
\draw[two,thick,densely dashed] (axis cs:1.1875,0)--(axis cs:1.1875,2.15);
\fill[two] (axis cs:1.1875,.62096) circle[radius=2.1pt];
\end{axis}
\end{tikzpicture}
\caption{One slice gives two quantities. Integrating the density along the dashed line in (a) gives the marginal density at the highlighted point in (b), up to normalization. Dividing the same profile by its integral gives the conditional density in Figure~\ref{fig:slice}. Contours show 5, 20, 50 and 80 percent of peak density.}
\label{fig:plane}
\end{figure*}
\section{Adaptive Construction}
\label{sec:method}

The reference-assisted fits in Section~\ref{sec:oracle} receive the exact marginal and are fitted at every quadrature node. They show what a sectional family can represent but are not a usable approximation. Here we build one, with an estimated marginal, interpolation between sections and independent draws, so that we can test whether the conclusions survive estimation and compare with RLA-F and a global mixture on equal terms.

\subsection{Integrating out the linear parameters}
\label{sec:model}

We use two networks small enough to check posterior accuracy by numerical integration. The first is the one-unit model of \citet{davidGeometry}. The second adds one input weight,
\begin{align}
 f_1(x)&=b+a\tanh(wx+u),\label{eq:network}\\
 f_2(x_1,x_2)&=b+a\tanh(wx_1+u+vx_2).\label{eq:network2}
\end{align}
Parameters have independent standard normal priors. Observations have independent Gaussian errors of precision $\alpha$. Write $h=(w,u)$ or $(w,u,v)$. Reversing the signs of $h$ and $a$ preserves the network and prior. We work on $w\geq0$, where the folded prior $p_0$ is twice the original density of $h$. To recover a draw in the original space, we reverse the signs of $h$ and $a$ together with probability one half.

At fixed $h$ both models reduce to linear regression. Let $A$ have a column of ones and a column of hidden activations. Completing the square for $\beta=(b,a)^\top$ gives
\begin{align}
 P &= I_2+\alpha A^\top A,\qquad m=\alpha P^{-1}A^\top y,\notag\\
 \beta\given h,y &\sim \Normal(m,P^{-1}).\label{eq:restore}
\end{align}
After integrating out $\beta$, the density of $h$ is proportional to $p_0(h)L(h)$, where
\begin{equation}
 L(h)=\frac{\exp[-(\|m\|^2+\alpha\|y-Am\|^2)/2]}
                  {\sqrt{\det P}} .\label{eq:collapsed}
\end{equation}
Restoring $\beta$ and the sign adds zero to forward KL because the target and approximation use the same conditional laws.

\subsection{How much mass belongs to a section?}

In both networks we choose $s=w$. At a given $w$, changing $u$ or $v$ leaves $w$ fixed, so the transverse coordinates are $z=u$ for $f_1$ and $z=(u,v)$ for $f_2$. The posterior can still couple all three weights.

Consider $f_1$. At each selected $w$, we integrate $p_0(w,u)L(w,u)$ over $u$ by quadrature. The logarithm of the integral is $\ell(w)$. Dividing each quadrature contribution by the integral gives the weights for fitting the law of $u$ at that $w$. Figure~\ref{fig:plane} shows how a single calculation supplies both quantities.

\subsection{Fitting and interpolating the conditionals}

The conditional model for $f_1$ is
\begin{equation}
 g_K(u\given w)=\sum_{j=1}^{K}\omega_j(w)
    \Normal\big(u\,;\mu_j(w),s_j^2(w)\big).\label{eq:mix}
\end{equation}
One Gaussian matches the weighted moments. For a higher component limit $K$, we run weighted EM from several starts \citep{dempster1977}, retaining the previous fit if it scores better. Training likelihood at a fitted section can only improve or stay fixed. Between sections it can deteriorate.

Before interpolating, we match active components across endpoints, maximizing the number of matches and then minimizing discrepancies in weight, mean and standard deviation. We interpolate these parameters linearly. An unmatched component keeps its mean and scale while its weight falls to zero at the other endpoint.

\subsection{Where should we add sections?}

A narrow peak can move while its mass barely changes. At each midpoint we check both the error in interpolated log mass and the loss in log likelihood relative to a fresh fit there. We prioritize large discrepancies in regions of appreciable mass, with a small preference for wider intervals (Appendix~\ref{app:fit}).

We start with 27 points on $[0,13]$ and 26 midpoints. Each of 26 splits adds two new midpoints, giving 105 sections. Fits with one, two and three components guide this shared grid. We linearly interpolate $\ell$, exponentiate and normalize analytically to obtain $\rh$.

Outside this interval the core vanishes, making global forward KL infinite. We give the prior a small fixed weight,
\begin{equation}
 q_K=(1-\epsilon)\qcore_K+\epsilon p_0,\quad
 \epsilon=10^{-6}.\label{eq:prior}
\end{equation}
The resulting marginal of $w$ is identical across component limits. To draw independently, choose a term in Eq.~\eqref{eq:prior}, draw $h$ from it, sample $\beta$ by Eq.~\eqref{eq:restore} and restore the sign.

\subsection{When a section has two coordinates}

For $f_2$ each section contains both $u$ and $v$. A bivariate mixture can fit their joint density. To see which variable needs a better fit, we also use $g(u\given w)h_v(v\given w,u)$. At fixed $w$,
\begin{align}
 \KL(p_{UV}\|g h_v)&=\KL(p_U\|g)\notag\\
 &\quad+\E_{p_U}\KL(p_{V\mid U}\|h_v).
 \label{eq:hierarchy}
\end{align}
The first term measures how well we place mass along $u$ within the section. The second measures how well we distribute that mass along $v$ for each $u$. To refine them separately, we fit both factors at two component limits. If the estimated fitting KL for a factor exceeds $0.002$ nat, we raise its limit from 3 to 6 components for $g$ or from 2 to 3 for $h_v$.

Blending neighboring densities directly can turn a moving peak into two stationary peaks. We first align their centers and widths. For endpoint densities $d_i$, interpolate means $m_i$ and standard deviations $s_i$ linearly at $t\in[0,1]$. With $(\lambda_0,\lambda_1)=(1-t,t)$, set
\begin{equation}
 d_t(x)=\sum_{i=0}^1 \lambda_i\frac{s_i}{s_t}
 d_i\!\left(m_i+\frac{s_i}{s_t}(x-m_t)\right).
 \label{eq:aligned}
\end{equation}
The Jacobians preserve normalization. The blend can use more components than either endpoint. We align $h_v$ along $u$, then both factors along $w$. We start with 65 values of $w$ and 65 values of $u$ per section. We refine the mass grid where integrated mass changes most under subdivision. Separate checks of the two conditional errors guide the addition of up to 64 further sections (Appendix~\ref{app:continuous}). The core $\rh(w)g(u\given w)h_v(v\given w,u)$ again receives the prior term in Eq.~\eqref{eq:prior}.

\section{Experimental Design}
\label{sec:evaluation}

\subsection{What each experiment tests}

\paragraph{One transverse variable.}
For $f_1$ we draw a network from the prior and observe three inputs, one uniform draw in each of $[-1.75,-0.75]$, $[-0.5,0.5]$ and $[0.75,1.75]$. We use two independent sets of 12 datasets. In each, six have exact responses and six have added noise of standard deviation $0.06$. Holding observations fixed, we use $\alpha=512$ and $32{,}768$, giving 24 targets per set.

The first set replicates a reference-assisted experiment. At every quadrature node, we supply the longitudinal mass and the weights for fitting the conditional. This removes interpolation and marginal estimation from the comparison. We fix the axis at $w$ throughout the replication. We compare coordinate systems on a separate exploratory set (Appendices~\ref{app:charts} and~\ref{app:oracle}).

On the second set, ATL constructs a continuous density from the unnormalized posterior. Pilot data determined the budget, fitting rules and tolerances. We froze the fitted densities before comparing them with the numerical reference.

\paragraph{Two transverse variables.}
For $f_2$ we observe four inputs, one per quadrant. Four development datasets at both precisions guide the choice of conditional family. We then test the continuous hierarchy on two cohorts of eight new datasets each at $\alpha=32{,}768$, half noiseless and half with the same added noise as above. All planned datasets count, including construction failures.

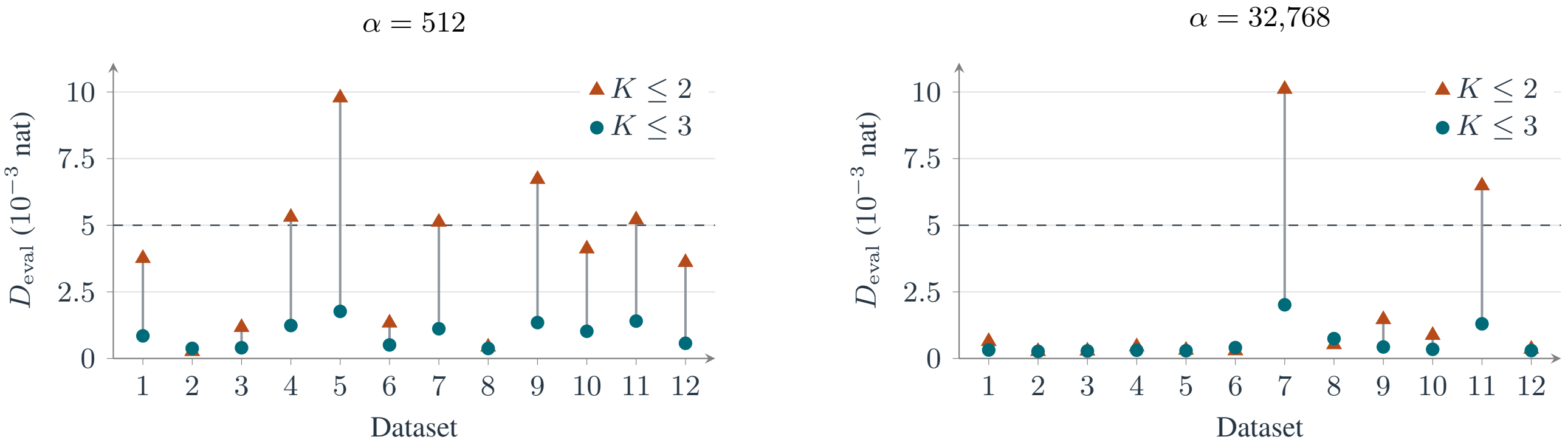
\begin{figure*}[t]
\centering
\pgfplotstableread[row sep=\\]{
teacher D2 D3 W2 W3 box2 box3 longitudinal \\
1 3.7584886 0.8490049 9.2351301 6.7787072 3.5584886 0.6490049 0.0010329737 \\
2 0.2652318 0.3794132 5.8819199 5.6612343 0.0652318 0.1794132 0.0018854667 \\
3 1.1682468 0.4031808 7.6890554 6.8613578 0.9682468 0.2031808 0.0009068346 \\
4 5.3052923 1.237697 19.99966 8.6899871 5.1052923 1.037697 0.0010518033 \\
5 9.7836607 1.7680545 15.081421 7.128738 9.5836607 1.5680545 0.0007574635 \\
6 1.3353199 0.508162 8.1836867 7.6054387 1.1353199 0.308162 0.0008885934 \\
7 5.1191445 1.1166173 13.166027 8.368948 4.9191445 0.9166173 0.0007073914 \\
8 0.4327146 0.3751324 7.6929338 7.2721211 0.2327146 0.1751323 0.0007627806 \\
9 6.7246951 1.3480388 20.0245114 9.7541809 6.5246951 1.1480388 0.00082761 \\
10 4.1153936 1.021625 11.1949452 8.3488861 3.9153936 0.821625 0.0006575229 \\
11 5.2094096 1.4042647 15.3364398 8.2857606 5.0094096 1.2042647 0.0001902763 \\
12 3.6073237 0.570468 9.1356246 7.0424568 3.4073237 0.370468 0.0004469517 \\
}\scoresDataA
\pgfplotstableread[row sep=\\]{
teacher D2 D3 W2 W3 box2 box3 longitudinal \\
1 0.6417014 0.3187382 7.2843923 7.2313933 0.4417014 0.1187381 0.001416187 \\
2 0.2660653 0.2660696 10.6047312 10.6047312 0.0660611 0.0660654 0.0193801158 \\
3 0.2839528 0.2817365 5.2687341 5.5413512 0.0839528 0.0817364 0.0015972149 \\
4 0.4429859 0.3085723 7.3370546 7.8971884 0.2429859 0.1085722 0.00139096 \\
5 0.3146426 0.2917278 7.1657359 7.2407885 0.1146418 0.0917271 0.003847403 \\
6 0.2920871 0.4083615 8.4434083 8.2377458 0.0920871 0.2083614 0.002402719 \\
7 10.1067835 2.0149947 12.7701005 6.4988774 9.9067835 1.8149947 0.0016878352 \\
8 0.5231926 0.7452059 11.9139932 10.3318045 0.3231925 0.5452058 0.019487209 \\
9 1.4629293 0.4326545 8.6196174 7.4261084 1.2629293 0.2326545 0.0010594282 \\
10 0.87219 0.3442565 8.058415 7.560651 0.67219 0.1442565 0.0053656952 \\
11 6.4837604 1.3009225 11.2363454 7.2962526 6.2837604 1.1009225 0.0022962163 \\
12 0.3517065 0.2974237 8.5588899 7.8668466 0.1517036 0.0974208 0.0022305069 \\
}\scoresDataB
\newcommand{\scorepanel}[2]{%
\begin{tikzpicture}
\begin{axis}[paper,width=.985\columnwidth,height=4.8cm,
   xmin=.4,xmax=12.6,ymin=0,ymax=11.1,
   xtick={1,2,...,12},ytick={0,2.5,5,7.5,10},
   xlabel={Dataset},ylabel={$\Dscore$ ($10^{-3}$ nat)},
   title={#2},title style={font=\small},
   legend columns=1,legend cell align=left,legend style={at={(.99,.995)},anchor=north east,fill=white},
   /pgf/number format/1000 sep={}]
\addplot[ink,dashed,thin,forget plot] coordinates {(.4,5)(12.6,5)};
\addplot[mark=triangle*,mark size=2.45pt,only marks,two,
    error bars/.cd,y dir=minus,y explicit,error mark=none,
    error bar style={draw=ink!52,line width=.75pt}]
    table[x=teacher,y=D2,y error minus expr={\thisrow{D2}-\thisrow{D3}}]{#1};
\addlegendentry{$K\leq 2$}
\addplot[only marks,three,mark=*,mark size=1.9pt]
    table[x=teacher,y=D3]{#1};
\addlegendentry{$K\leq 3$}
\end{axis}
\end{tikzpicture}}
\scorepanel{\scoresDataA}{$\alpha=512$}\hfill
\scorepanel{\scoresDataB}{$\alpha=32{,}768$}
\caption{Continuous ATL fits on the second set of 12 datasets. Each vertical line connects two fits to the same observations on the same grid. Seven triangles lie above the dashed threshold, five at the lower precision and two at the higher one. All circles lie below it. Datasets 1--6 have noiseless responses, and datasets 7--12 have added noise.}
\label{fig:scores}
\end{figure*}

\subsection{Posterior and predictive accuracy}

\paragraph{Posterior.}
Forward KL penalizes an approximation for assigning too little density where the posterior puts mass. Our tolerance is $0.005$ nat. With reference masses we evaluate integrated conditional KL. For continuous fits we compare the posterior $\pi_D$ conditioned on an evaluation box $D$ with the candidate density normalized over its full domain. For $f_1$ the decision score $\Dscore$ takes the larger of two KL estimates and adds allowances for integration and tails. We report the finer box KL separately. These are numerical checks without a certified error bound (Appendix~\ref{app:eval}). For $f_2$ we use independent importance samples and numerical intervals (Appendices~\ref{app:continuous} and~\ref{app:confirm}).

\paragraph{Prediction.}
Let $c_x$ contain one and the hidden activation at $x$. By Eq.~\eqref{eq:restore}, the latent predictive CDF is
\begin{equation}
 F_{K,x}(t)=\E_{q_K}\!\left[
 \Phi\!\left(\frac{t-c_x^\top m}{\sqrt{c_x^\top P^{-1}c_x}}\right)
 \right].\label{eq:predict}
\end{equation}
Here $\Phi$ is the standard normal CDF. A future observation adds $1/\alpha$ to the variance. Moving mass between parameter values that give similar conditional probabilities barely changes this average.

We compare latent and noisy predictions by $W_1$, averaging absolute quantile differences in units of the reference standard deviation. For $f_1$, we check both laws at the three observed inputs and at $-4,-2,2,4$, all outside the training range. Four projections of the latent vector at $(-4,-2,0,2,4)$ bring the total to 18 quantities in five groups. For $f_2$, we check both laws at the four training inputs, on a nine-point grid and along three projections of the grid values, giving 32 quantities in six groups (Appendix~\ref{app:multivariate}).

These projections probe dependence without determining the full joint law. Each group must have mean distance at most $0.03$ and maximum at most $0.08$. We evaluate prediction even when KL exceeds tolerance. A joint pass requires both decisions to be resolved and favorable.

\begin{table}[t]
\centering
\caption{Reference-assisted fits on 24 targets. All fits share the same marginal. Three targets needed finer quadrature panels.}
\label{tab:expressivity}
\small
\begin{tabular}{@{}lrrr@{}}
\toprule
Fitted components & $1$ & $\leq2$ & $\leq3$\\
\midrule
Posterior criterion & 9 & 17 & 24\\
Predictive criterion & 12 & 24 & 24\\
Both criteria & 9 & 17 & 24\\
\bottomrule
\end{tabular}
\end{table}

\subsection{Comparisons on the second network}

On the first cohort we fit Euclidean and tangent Gaussians in both the original five dimensions and the three remaining after integration. In the latter case both methods benefit from the same exact integration as ATL. We fit means and covariances by matching posterior quantiles along 24 directions in parameter space. Training and validation use the same weighted samples across methods, independently of evaluation.

To measure the contribution of transport, we replace each geodesic map with its affine counterpart and refit. Each pair shares a base point, whitening transform and search budget. We also fit a Euclidean Gaussian from five initializations in each space (Appendix~\ref{app:laplace}).

For both cohorts we fit a global Gaussian mixture (GMM) by weighted EM on $2^{18}$ importance samples in three dimensions, with the same prior term and exact restoration as ATL. We selected 128 components retrospectively in the first cohort and fixed that choice before the second (Appendix~\ref{app:global}).

\section{Results}
\label{sec:results}

\subsection{Is one Gaussian per section sufficient?}
\label{sec:oracle}

A Gaussian fitted to each section already has more freedom than classical Laplace: its mean and variance can change with $w$. With reference masses and conditional moments, a single Gaussian met the posterior criterion on nine of 24 targets (Table~\ref{tab:expressivity}). By Eq.~\eqref{eq:gaussianprojection}, the residual measures the departure from Gaussian shape within sections, up to quadrature error. This test does not isolate the gain from bending the mean alone. Allowing two components raised the count to 17. With three, all 24 passed. We next ask whether these gains survive estimation of the marginal and interpolation between sections.

\subsection{Does the gain persist with an estimated marginal?}
\label{sec:construction_results}

\begin{table}[t]
\caption{Continuous fits on 24 new targets. ATL estimates the marginal and fits both mixtures on the same grid. KL rows report the finer box integral before numerical allowances.}
\label{tab:main}
\centering
\small
\begin{tabular}{@{}lrr@{}}
\toprule
Fitted components & $\leq 2$ & $\leq 3$\\
\midrule
Predictive checks & 24/24 & 24/24\\
Both criteria, $\alpha=512$ & 7/12 & 12/12\\
Both criteria, $\alpha=32{,}768$ & 10/12 & 12/12\\
Both criteria, pooled & 17/24 & 24/24\\
Both precisions per dataset & 7/12 & 12/12\\
\midrule
Median KL ($10^{-3}$ nat) & 1.052 & 0.270\\
Largest KL ($10^{-3}$ nat) & 9.907 & 1.815\\
Largest group mean $W_1$ & 0.0168 & 0.0099\\
Largest individual $W_1$ & 0.0200 & 0.0106\\
\bottomrule
\end{tabular}
\end{table}

On 12 new datasets at two precisions, the continuous fits gave the same posterior pass counts as the reference-assisted fits at both limits (Table~\ref{tab:main}). One component per section again passed on nine of 24 (Appendix~\ref{app:twobytwo}). The seven misses with two components occurred on five datasets (Figure~\ref{fig:scores}). For the target in Figure~\ref{fig:slice}, the score fell from $0.01011$ to $0.00201$ nat. Both fits passed every predictive check. Those checks alone would have given us no reason to allow a third component.

\subsection{Errors within and between sections}
\label{sec:loss}

\paragraph{Within sections.}
The marginal term in Eq.~\eqref{eq:chain} had median $1.23\times10^{-6}$ nat and maximum $1.95\times10^{-5}$ nat on the evaluation box. At the higher component limit the conditional term still accounted for a median of $99.6\%$ of the remaining KL. Improving the marginal alone could therefore remove very little absolute error.

The finer box KL fell on 20 of 24 targets and on ten of twelve datasets after averaging the two precisions.

\begin{figure}[t]
\centering
\begin{tikzpicture}
\begin{axis}[paper,width=.99\columnwidth,height=4.45cm,
    xmin=.265,xmax=.705,ymin=-9.8,ymax=3.3,
    xtick={.3,.4,.5,.6,.7},ytick={-9,-6,-3,0,3},
    xlabel={Weight $w$},ylabel={$10^3 G(w)$},
    /pgf/number format/1000 sep={}]
\addplot[ink!45,thin] coordinates {(.265,0)(.705,0)};
\addplot[three,fill=three!12,line width=1pt]
   table[x=w,y expr={1000*\thisrow{gain}}]{figures/interpolation.dat} \closedcycle;
\addplot[ink,mark=*,mark size=1.3pt,only marks,
    restrict expr to domain={\thisrow{knot}}{1:1}]
   table[x=w,y expr={1000*\thisrow{gain}}]{figures/interpolation.dat};
\end{axis}
\end{tikzpicture}
\caption{Local gain from a third component in the high-precision case with the largest KL increase. Positive values favor three components. The loss near $w=0.516$ occurs halfway between fitted sections (dots).}
\label{fig:loss}
\end{figure}
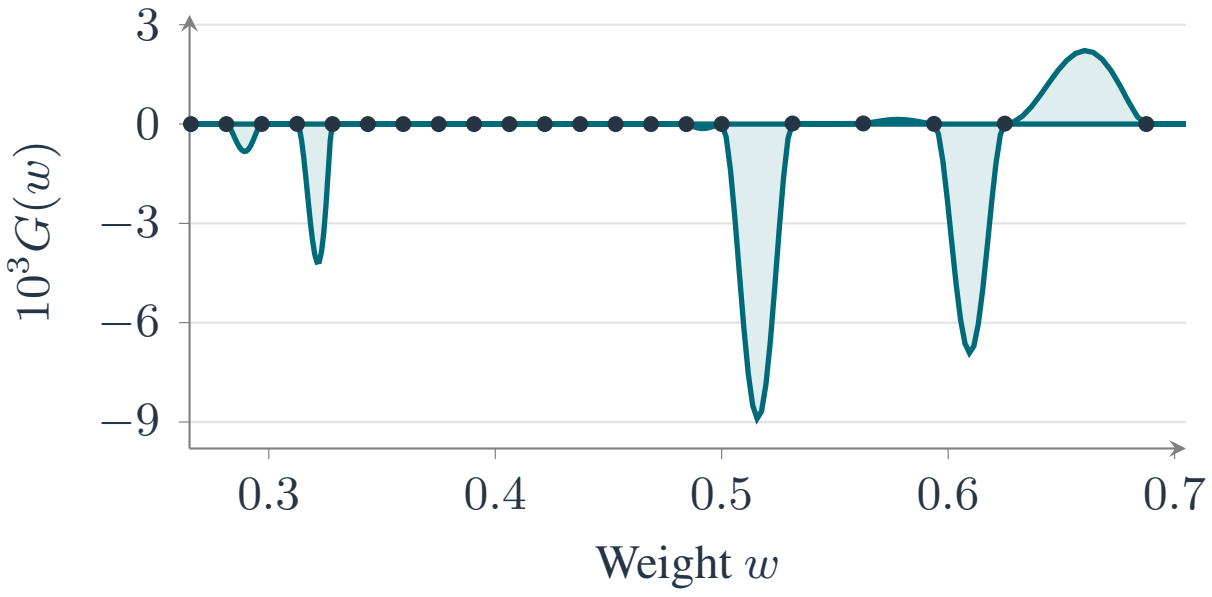

\paragraph{Between sections.}
Why did KL increase on four targets? In the largest increase, chosen retrospectively, KL rose from $0.000323$ to $0.000545$ nat. Both fits still passed. To locate the loss, we computed
\begin{equation}
 G(w)=\int_{-9}^{9}\pi_D(w,u)
        \log\frac{q_3(w,u)}{q_2(w,u)}\,du .
 \label{eq:gain}
\end{equation}
Integrating $G$ over $w$ gives the box KL for two components minus that for three. At every fitted point the gain was nonnegative to numerical precision. Between points it could be sharply negative (Figure~\ref{fig:loss}).

One interval, $[0.5,0.53125]$, accounted for $65\%$ of the net increase. The component carrying most weight shifted from the lowest to the highest mean. The interpolated means moved closer together, leaving the midpoint standard deviation about $7\%$ too small ($0.02168$ versus $0.02328$).

\subsection{Can a different axis simplify the sections?}
\label{sec:charts}

The shape of a slice depends on how we cut the ridge. On a separate exploratory set, a principal axis and normal sections of a fitted quadratic curve each raised the single-Gaussian joint pass count from 9 to 11 of 24. With three components both fell short of the fixed $w$ axis (20 versus 24), with identical predictive counts. All four misses were at low precision. Refitting on the bounded sections recovered one posterior pass per system (Appendix~\ref{app:charts}).

\subsection{Dependence within a two-dimensional section}
\label{sec:multivariate}

With $w$ fixed in the second network, a section must capture the dependence between $u$ and $v$. On the development targets the median integrated conditional KL with reference masses fell from $0.402$ nat for diagonal Gaussians to $0.140$ with full covariance and $0.00556$ with up to four components. These medians include unresolved estimates. On one high-precision target cubature confirmed an error of $0.0724$ nat even with four components.

\paragraph{Which conditional needs more components?}
To inspect the two terms in Eq.~\eqref{eq:hierarchy}, we chose five sections per development target at the 5th, 25th, 50th, 75th and 95th percentiles of $w$. A joint eight-component mixture and a hierarchy with limits $(3,2)$ each passed 32 times, with 29 shared successes. Reversing the order of conditioning reduced the hierarchy's count to 24.

We increased one component limit at a time on the eight sections where the hierarchy missed the tolerance. Improving $u$ given $w$ resolved five. Improving $v$ given $(w,u)$ resolved the other three (Figure~\ref{fig:multiDiagnostic} and Appendix~\ref{app:selective}). More EM iterations at the original limits resolved none. These retrospective tests informed the local fitting rule. On three development targets, both that rule and a fixed increase in the first limit met the integrated tolerance with reference masses (Appendix~\ref{app:capacity}).

\begin{table}[t]
\centering\small
\caption{Two transverse variables, first cohort. Counts out of eight after numerical refinement. KL is in nat. Fixed component limits use the adaptive grid.}
\label{tab:continuous}
\begin{tabular}{@{}lrrr@{}}
\toprule
Family & Median KL & Predictive & Both \\
\midrule
Joint, cap 8 & 0.717 & 4 & 0 \\
Direct blend & 0.4935 & 4 & 1 \\
Aligned & 0.1449 & 3 & 2 \\
Aligned + mass & 0.0449 & 6 & 3 \\
Fixed $(3,2)$ & 0.002977 & 7 & 5 \\
Fixed $(6,3)$ & 0.0007771 & 7 & 6 \\
Adaptive & 0.001216 & 7 & 6 \\
\bottomrule
\end{tabular}

\end{table}

\paragraph{From sections to a continuous density.}
\label{sec:continuous}
In two development datasets a direct blend produced two peaks where a single narrow peak should move. Alignment and grid refinement brought three high-precision development targets within both tolerances (Appendix~\ref{app:continuous}).

On the first test cohort, the initial evaluation gave three joint passes, one failure and four inconclusive decisions. Refining the references and evaluation domain retrospectively resolved all four without changing any fit. Six of eight passed both criteria (Table~\ref{tab:continuous}). The two misses had KL $0.1991$ and $0.00847$ nat. Only the first failed prediction.

The joint mixture and the hierarchy had tied on individual sections, but not as continuous fits (Table~\ref{tab:continuous}).

On the prospective cohort the unchanged procedure produced seven fits, and all seven passed both tests with median KL $0.00056$ nat. On the eighth, a section had its main peak near $v=9.38$, outside the integration range $[-9,9]$, and too few quadrature points carried weight to initialize the mixture. The omitted region held less than $2.16\times10^{-11}$ of the posterior mass (Appendix~\ref{app:confirm}), yet this one section halted the fit. We count it as a construction failure.

On the seven completed fits, keeping the estimated marginal and replacing the hierarchy with bivariate mixtures on a different grid preserved all seven predictive passes. Six replacements failed KL and one was inconclusive. Both grid and family changed, so we cannot attribute the loss to either alone (Appendix~\ref{app:confirm}).

\subsection{Can fitting a better Gaussian close the gap?}
\label{sec:laplacecomparison}

The comparison so far has varied the law within a section. Could we achieve similar predictive accuracy by fitting a single Gaussian before geodesic transport?

\begin{table}[t]
\centering\small
\caption{Predictive comparison at matched sample counts. E and H denote Euclidean and Hausdorff bases. Counts are passes, failures and inconclusive decisions out of eight. $W$ is the largest group mean standardized Wasserstein distance. The threshold is $0.03$.}
\label{tab:laplacecomparison}
\begin{tabular}{@{}lrr@{}}
\toprule
Method & Pass/fail/? & Median $W$\\
\midrule
\textbf{ATL} & 7/1/0 & 0.0067\\
Laplace, 5D & 0/5/3 & 2.070\\
Laplace, 3D & 0/6/2 & 1.177\\
Fitted Gaussian, 5D & 0/3/5 & 1.682\\
Fitted Gaussian, 3D & 0/6/2 & 0.428\\
Fitted RLA-F, 5D E & 0/8/0 & 0.256\\
Fitted RLA-F, 5D H & 0/8/0 & 0.204\\
Fitted RLA-F, 3D E & 0/8/0 & 0.127\\
Fitted RLA-F, 3D H & 0/8/0 & 0.123\\
\bottomrule
\end{tabular}

\end{table}

On the first cohort, fitting reduced the predictive error of RLA-F in 29 of 32 comparisons.

The lowest median $W$ among fitted RLA-F variants was $0.123$. Even the closest fit ($0.0362$) exceeded the $0.03$ threshold. All 32 failed. ATL passed on seven datasets and had lower $W$ on all eight (Table~\ref{tab:laplacecomparison}). No Euclidean Gaussian control passed.

In 3D, seven datasets have resolved KL. Median KL is $0.00113$ nat for ATL and $4.33$ for the fitted Gaussian, or $3.85$ with ATL's prior component (Appendix~\ref{app:sensitivity}). All 42 resolved contrasts with Gaussian controls favor ATL.

\subsection{A global mixture as a control}
\label{sec:globalcost}

If what remains is a problem of shape, any family with non-Gaussian conditionals could fix it, with or without sections, including a global Gaussian mixture (Section~\ref{sec:globalmix}). In both networks mixtures passed under either construction and Gaussians mostly failed (Table~\ref{tab:familyConstruction}). This includes the Gaussian of linearized Laplace \citep{daxberger2021} on all four parameters of the first network, which passed on no target.

\begin{table}[h]
\centering\small
\caption{Joint passes by family and construction (Appendix~\ref{app:twobytwo}). Second network: 16 datasets for the mixtures, 15 for the sectional Gaussian, which uses ATL's moments. First network: continuous fits (Section~\ref{sec:construction_results}), not reference-assisted ones (Section~\ref{sec:oracle}); the global Gaussian matches the posterior mean and covariance, and Laplace approximations also passed on none; $^\dagger$fitted Gaussians, first cohort only.}
\label{tab:familyConstruction}
\begin{tabular}{@{}lrrrr@{}}
\toprule
&\multicolumn{2}{c}{First network}&\multicolumn{2}{c}{Second network}\\
\cmidrule(lr){2-3}\cmidrule(l){4-5}
Family & Sections & Global & Sections & Global\\
\midrule
Gaussian & 9/24 & 0/24 & 3/15 & 0/8$^\dagger$\\
Mixture & 24/24 & 24/24 & 13/16 & 15/16\\
\bottomrule
\end{tabular}
\end{table}

On the second network the global mixture met both criteria more often, yet ATL often had the smaller KL. Of the 15 datasets with both fits, eight paired comparisons favored ATL, two favored the GMM and five were inconclusive (Table~\ref{tab:globalpairs}).

There ATL required roughly a thousand times as many target evaluations (Table~\ref{tab:costs}), not counting the fit of the mixture to its weighted sample, so on these posteriors a global mixture is the cheaper fix. On the first network, with one-dimensional sections, ATL used less than a quarter of the GMM's evaluations (Appendix~\ref{app:twobytwo}).

\section{Discussion and Conclusion}

Following the ridge was not enough in these networks. Even the KL-optimal Gaussian in every section (Eq.~\eqref{eq:gaussianprojection}) passed on only nine of 24 targets, and no fitted RLA-F variant met the predictive tolerance. Fixing only the sections was not enough either: on the 24 continuous-fit targets, each Gaussian marginal of $w$ we tested already cost at least $0.066$ nat (Appendix~\ref{app:twobytwo}). Three results bear on practice.

\paragraph{More precision made the global Gaussian worse.}
On the first network, from $\alpha=512$ to $\alpha=32{,}768$, the median score of the moment-matched Gaussian rose from $0.27$ to $0.95$ nat, and that of linearized Laplace from $0.49$ to $3.16$. One fitted Gaussian per section passed on seven of 12 new targets at $\alpha=32{,}768$, but on two of 12 at $\alpha=512$. The error left within Gaussian sections was larger at the lower precision (Appendix~\ref{app:twobytwo}).

\paragraph{A predictive check is not a posterior check.}
Predictive checks flagged none of the seven targets that needed a third component. On the first network every law that passed prediction but missed the posterior criterion scored below $0.039$ nat (Appendix~\ref{app:twobytwo}). For predictive laws under a shared observation model, data processing gives $\KL(P_\pi^x\|P_q^x)\leq\KL(\pi\|q)$ with no general reverse bound. Our checks use $W_1$, so the bound only shows why such a gap can occur.

\paragraph{The error can be located one section at a time.}
Because KL adds over sections (Eq.~\eqref{eq:chain}), each term needs only integrals of the dimension of a section, and the terms show where the shape goes wrong. On the first network the conditional term carried a median of $99.6\%$ of the remaining KL. In eight failing bivariate sections, the larger term named the factor to enrich (Section~\ref{sec:multivariate}). Placement mattered too: on the first cohort, evenly spaced sections halved the joint passes, from six to three, while fixed limits $(6,3)$ did as well as adaptive ones (Appendix~\ref{app:continuous}).

These conclusions come from two networks with at most three nonlinear parameters after integration. The second network's cohorts used one precision, which mattered on the first, and eight datasets per cohort cannot separate methods that differ by one or two passes. Whether the same errors appear in larger networks remains open.

\clearpage
\section*{Impact Statement}

Agreement on selected predictions can mask posterior errors. Applications should assess uncertainty for the quantities relevant to their decisions.

\section*{AI Disclosure Statement}

Generative AI tools assisted with derivations, experiment design, coding, literature review, figures and drafting. Every reported number was checked against the saved outputs of the experiments, and key quantities were recomputed independently. The author retains responsibility.

\bibliography{references}

\begin{thebibliography}{45}
\providecommand{\natexlab}[1]{#1}
\providecommand{\url}[1]{\texttt{#1}}
\expandafter\ifx\csname urlstyle\endcsname\relax
  \providecommand{\doi}[1]{doi: #1}\else
  \providecommand{\doi}{doi: \begingroup \urlstyle{rm}\Url}\fi

\bibitem[Arenz et~al.(2020)Arenz, Zhong, and Neumann]{arenz2020}
Arenz, O., Zhong, M., and Neumann, G.
\newblock Trust-region variational inference with {Gaussian} mixture models.
\newblock \emph{Journal of Machine Learning Research}, 21\penalty0
  (163):\penalty0 1--60, 2020.
\newblock URL \url{https://www.jmlr.org/papers/v21/19-524.html}.

\bibitem[Baptista et~al.(2024)Baptista, Marzouk, and Zahm]{baptista2024maps}
Baptista, R., Marzouk, Y., and Zahm, O.
\newblock On the representation and learning of monotone triangular transport
  maps.
\newblock \emph{Foundations of Computational Mathematics}, 24:\penalty0
  2063--2108, 2024.
\newblock \doi{10.1007/s10208-023-09630-x}.

\bibitem[Bergamin et~al.(2023)Bergamin, Moreno-Mu{\~n}oz, Hauberg, and
  Arvanitidis]{bergamin2023}
Bergamin, F., Moreno-Mu{\~n}oz, P., Hauberg, S., and Arvanitidis, G.
\newblock Riemannian {Laplace} approximations for {Bayesian} neural networks.
\newblock In \emph{Advances in Neural Information Processing Systems},
  volume~36, pp.\  31066--31095, 2023.
\newblock URL \url{https://openreview.net/forum?id=bHS7qjLOAy}.

\bibitem[Bilodeau et~al.(2024)Bilodeau, Stringer, and Tang]{bilodeau2024}
Bilodeau, B., Stringer, A., and Tang, Y.
\newblock Stochastic convergence rates and applications of adaptive quadrature
  in {Bayesian} inference.
\newblock \emph{Journal of the American Statistical Association}, 119\penalty0
  (545):\penalty0 690--700, 2024.
\newblock \doi{10.1080/01621459.2022.2141635}.

\bibitem[Bishop(1994)]{bishop1994}
Bishop, C.~M.
\newblock Mixture density networks.
\newblock Technical Report NCRG/94/004, Aston University, 1994.

\bibitem[Bornkamp(2011)]{bornkamp2011}
Bornkamp, B.
\newblock Approximating probability densities by iterated {Laplace}
  approximations.
\newblock \emph{Journal of Computational and Graphical Statistics}, 20\penalty0
  (3):\penalty0 656--669, 2011.
\newblock \doi{10.1198/jcgs.2011.10099}.

\bibitem[Capp{\'e} et~al.(2008)Capp{\'e}, Douc, Guillin, Marin, and
  Robert]{cappe2008}
Capp{\'e}, O., Douc, R., Guillin, A., Marin, J.-M., and Robert, C.~P.
\newblock Adaptive importance sampling in general mixture classes.
\newblock \emph{Statistics and Computing}, 18:\penalty0 447--459, 2008.

\bibitem[Cui \& Dolgov(2022)Cui and Dolgov]{cuidolgov2022}
Cui, T. and Dolgov, S.
\newblock Deep composition of tensor-trains using squared inverse {Rosenblatt}
  transports.
\newblock \emph{Foundations of Computational Mathematics}, 22\penalty0
  (6):\penalty0 1863--1922, 2022.
\newblock \doi{10.1007/s10208-021-09537-5}.

\bibitem[Da~Costa et~al.(2025)Da~Costa, Mucs{\'a}nyi, and
  Hennig]{dacosta2025geometric}
Da~Costa, N., Mucs{\'a}nyi, B., and Hennig, P.
\newblock Geometric {Gaussian} approximations of probability distributions.
\newblock In \emph{Geometric Science of Information (GSI 2025)}, Lecture Notes
  in Computer Science, pp.\  125--132. Springer, 2025.

\bibitem[David(2026{\natexlab{a}})]{david2026trl}
David, R.~P.
\newblock Tubular {Low-Rank} {Laplace} approximations for {Bayesian} neural
  networks, 2026{\natexlab{a}}.
\newblock URL \url{https://arxiv.org/abs/2512.24381v3}.
\newblock arXiv:2512.24381v3.

\bibitem[David(2026{\natexlab{b}})]{davidGeometry}
David, R.~P.
\newblock When geometry is not enough: Expressivity limits of {Fisher}-metric
  {Gaussian} approximations, 2026{\natexlab{b}}.
\newblock URL \url{https://arxiv.org/abs/2612.09160}.
\newblock arXiv:2612.09160.

\bibitem[Daxberger et~al.(2021)Daxberger, Kristiadi, Immer, Eschenhagen, Bauer,
  and Hennig]{daxberger2021}
Daxberger, E., Kristiadi, A., Immer, A., Eschenhagen, R., Bauer, M., and
  Hennig, P.
\newblock Laplace redux: Effortless {Bayesian} deep learning.
\newblock In \emph{Advances in Neural Information Processing Systems},
  volume~34, pp.\  20089--20103, 2021.

\bibitem[Dempster et~al.(1977)Dempster, Laird, and Rubin]{dempster1977}
Dempster, A.~P., Laird, N.~M., and Rubin, D.~B.
\newblock Maximum likelihood from incomplete data via the {EM} algorithm.
\newblock \emph{Journal of the Royal Statistical Society, Series B},
  39\penalty0 (1):\penalty0 1--38, 1977.

\bibitem[Deng et~al.(2022)Deng, Zhou, and Zhu]{deng2022ella}
Deng, Z., Zhou, F., and Zhu, J.
\newblock Accelerated linearized {Laplace} approximation for {Bayesian} deep
  learning.
\newblock In \emph{Advances in Neural Information Processing Systems},
  volume~35, 2022.

\bibitem[Deshpande et~al.(2024)Deshpande, Ghosh, Nguyen, and
  Broderick]{deshpande2024testll}
Deshpande, S.~K., Ghosh, S., Nguyen, T.~D., and Broderick, T.
\newblock Are you using test log-likelihood correctly?
\newblock \emph{Transactions on Machine Learning Research}, 2024.

\bibitem[Dolgov et~al.(2020)Dolgov, Anaya-Izquierdo, Fox, and
  Scheichl]{dolgov2020}
Dolgov, S., Anaya-Izquierdo, K., Fox, C., and Scheichl, R.
\newblock Approximation and sampling of multivariate probability distributions
  in the tensor train decomposition.
\newblock \emph{Statistics and Computing}, 30:\penalty0 603--625, 2020.
\newblock \doi{10.1007/s11222-019-09910-z}.

\bibitem[Durante et~al.(2024)Durante, Pozza, and Szab{\'o}]{durante2024skewed}
Durante, D., Pozza, F., and Szab{\'o}, B.
\newblock Skewed {Bernstein--von Mises} theorem and skew-modal approximations.
\newblock \emph{The Annals of Statistics}, 52\penalty0 (6):\penalty0
  2714--2737, 2024.

\bibitem[Eschenhagen et~al.(2021)Eschenhagen, Daxberger, Hennig, and
  Kristiadi]{eschenhagen2021mixtures}
Eschenhagen, R., Daxberger, E., Hennig, P., and Kristiadi, A.
\newblock Mixtures of {Laplace} approximations for improved post-hoc
  uncertainty in deep learning.
\newblock In \emph{Bayesian Deep Learning Workshop at NeurIPS}, 2021.
\newblock URL \url{https://arxiv.org/abs/2111.03577}.

\bibitem[Foong et~al.(2020)Foong, Burt, Li, and Turner]{foong2020}
Foong, A. Y.~K., Burt, D.~R., Li, Y., and Turner, R.~E.
\newblock On the expressiveness of approximate inference in {Bayesian} neural
  networks.
\newblock In \emph{Advances in Neural Information Processing Systems},
  volume~33, 2020.

\bibitem[Gelberg et~al.(2024)Gelberg, van~der Ouderaa, van~der Wilk, and
  Gal]{gelberg2024symmetries}
Gelberg, Y., van~der Ouderaa, T. F.~A., van~der Wilk, M., and Gal, Y.
\newblock Variational inference failures under model symmetries: Permutation
  invariant posteriors for {Bayesian} neural networks, 2024.
\newblock arXiv:2408.05496.

\bibitem[Ghahramani \& Jordan(1993)Ghahramani and Jordan]{ghahramani1993}
Ghahramani, Z. and Jordan, M.~I.
\newblock Supervised learning from incomplete data via an {EM} approach.
\newblock In \emph{Advances in Neural Information Processing Systems},
  volume~6, 1993.

\bibitem[Hesterberg(1995)]{hesterberg1995}
Hesterberg, T.
\newblock Weighted average importance sampling and defensive mixture
  distributions.
\newblock \emph{Technometrics}, 37\penalty0 (2):\penalty0 185--194, 1995.
\newblock \doi{10.1080/00401706.1995.10484303}.

\bibitem[Izmailov et~al.(2020)Izmailov, Maddox, Kirichenko, Garipov, Vetrov,
  and Wilson]{izmailov2020subspace}
Izmailov, P., Maddox, W.~J., Kirichenko, P., Garipov, T., Vetrov, D., and
  Wilson, A.~G.
\newblock Subspace inference for {Bayesian} deep learning.
\newblock In \emph{Proceedings of the 35th Uncertainty in Artificial
  Intelligence Conference}, volume 115 of \emph{Proceedings of Machine Learning
  Research}, pp.\  1169--1179, 2020.
\newblock URL \url{https://proceedings.mlr.press/v115/izmailov20a.html}.

\bibitem[Izmailov et~al.(2021)Izmailov, Vikram, Hoffman, and
  Wilson]{izmailov2021hmc}
Izmailov, P., Vikram, S., Hoffman, M.~D., and Wilson, A.~G.
\newblock What are {Bayesian} neural network posteriors really like?
\newblock In \emph{Proceedings of the 38th International Conference on Machine
  Learning}, volume 139 of \emph{Proceedings of Machine Learning Research},
  pp.\  4629--4640, 2021.
\newblock URL \url{https://proceedings.mlr.press/v139/izmailov21a.html}.

\bibitem[Katsevich(2023)]{katsevich2023skew}
Katsevich, A.
\newblock The {Laplace} approximation accuracy in high dimensions: A refined
  analysis and new skew adjustment, 2023.
\newblock arXiv:2306.07262.

\bibitem[Kobialka et~al.(2026)Kobialka, Kolb, Sommer, Dold, Kwon, and
  R{\"u}gamer]{kobialka2026priors}
Kobialka, J., Kolb, C., Sommer, E., Dold, D., Kwon, J., and R{\"u}gamer, D.
\newblock On the interplay of priors and overparametrization in {Bayesian}
  neural network posteriors.
\newblock In \emph{Proceedings of the 29th International Conference on
  Artificial Intelligence and Statistics}, volume 300 of \emph{Proceedings of
  Machine Learning Research}, 2026.

\bibitem[Kristiadi et~al.(2022)Kristiadi, Eschenhagen, and
  Hennig]{kristiadi2022refinement}
Kristiadi, A., Eschenhagen, R., and Hennig, P.
\newblock Posterior refinement improves sample efficiency in {Bayesian} neural
  networks.
\newblock In \emph{Advances in Neural Information Processing Systems},
  volume~35, 2022.

\bibitem[Kurle et~al.(2022)Kurle, Herbrich, Januschowski, Wang, and
  Gasthaus]{kurle2022invariances}
Kurle, R., Herbrich, R., Januschowski, T., Wang, Y., and Gasthaus, J.
\newblock On the detrimental effect of invariances in the likelihood for
  variational inference.
\newblock In \emph{Advances in Neural Information Processing Systems},
  volume~35, 2022.

\bibitem[Laurent et~al.(2024)Laurent, Aldea, and Franchi]{laurent2024symmetry}
Laurent, O., Aldea, E., and Franchi, G.
\newblock A symmetry-aware exploration of {Bayesian} neural network posteriors.
\newblock In \emph{International Conference on Learning Representations}, 2024.

\bibitem[MacKay(1992)]{mackay1992}
MacKay, D. J.~C.
\newblock Bayesian interpolation.
\newblock \emph{Neural Computation}, 4\penalty0 (3):\penalty0 415--447, 1992.
\newblock \doi{10.1162/neco.1992.4.3.415}.

\bibitem[Marzouk et~al.(2017)Marzouk, Moselhy, Parno, and
  Spantini]{marzouk2017}
Marzouk, Y., Moselhy, T., Parno, M., and Spantini, A.
\newblock Sampling via measure transport: An introduction.
\newblock In \emph{Handbook of Uncertainty Quantification}, pp.\  785--825.
  Springer, 2017.
\newblock \doi{10.1007/978-3-319-12385-1_23}.

\bibitem[Miller et~al.(2017)Miller, Foti, and Adams]{miller2017}
Miller, A.~C., Foti, N.~J., and Adams, R.~P.
\newblock Variational boosting: Iteratively refining posterior approximations.
\newblock In \emph{Proceedings of the 34th International Conference on Machine
  Learning}, volume~70 of \emph{Proceedings of Machine Learning Research}, pp.\
   2420--2429, 2017.
\newblock URL \url{https://proceedings.mlr.press/v70/miller17a.html}.

\bibitem[Norets(2010)]{norets2010}
Norets, A.
\newblock Approximation of conditional densities by smooth mixtures of
  regressions.
\newblock \emph{The Annals of Statistics}, 38\penalty0 (3):\penalty0
  1733--1766, 2010.
\newblock \doi{10.1214/09-AOS765}.

\bibitem[Ortega et~al.(2024)Ortega, Rodriguez~Santana, and
  Hern{\'a}ndez-Lobato]{ortega2024valla}
Ortega, L.~A., Rodriguez~Santana, S., and Hern{\'a}ndez-Lobato, D.
\newblock Variational linearized {Laplace} approximation for {Bayesian} deep
  learning.
\newblock In \emph{Proceedings of the 41st International Conference on Machine
  Learning}, volume 235 of \emph{Proceedings of Machine Learning Research},
  pp.\  38815--38836. PMLR, 2024.
\newblock URL \url{https://proceedings.mlr.press/v235/ortega24a.html}.

\bibitem[Rue et~al.(2009)Rue, Martino, and Chopin]{rue2009}
Rue, H., Martino, S., and Chopin, N.
\newblock Approximate {Bayesian} inference for latent {Gaussian} models by
  using integrated nested {Laplace} approximations.
\newblock \emph{Journal of the Royal Statistical Society, Series B},
  71\penalty0 (2):\penalty0 319--392, 2009.
\newblock \doi{10.1111/j.1467-9868.2008.00700.x}.

\bibitem[R{\"u}gamer(2026)]{rugamer2026epistemic}
R{\"u}gamer, D.
\newblock On the epistemic uncertainty of overparametrized neural networks.
\newblock In \emph{Proceedings of the 43rd International Conference on Machine
  Learning}, volume 306 of \emph{Proceedings of Machine Learning Research},
  pp.\  106165--106185, 2026.

\bibitem[Sharp et~al.(2026)Sharp, van Bloemen~Waanders, and
  Marzouk]{sharp2026transport}
Sharp, D., van Bloemen~Waanders, B., and Marzouk, Y.
\newblock Sampling through iterated approximation: Gradient-free and
  multi-fidelity {Bayesian} inference via transport, 2026.
\newblock URL \url{https://arxiv.org/abs/2603.12448}.
\newblock arXiv:2603.12448.

\bibitem[Spokoiny(2023)]{spokoiny2023mixed}
Spokoiny, V.
\newblock Mixed {Laplace} approximation for marginal posterior and {Bayesian}
  inference in error-in-operator model, 2023.
\newblock arXiv:2305.09336.

\bibitem[Stringer et~al.(2023)Stringer, Brown, and Stafford]{stringer2023}
Stringer, A., Brown, P., and Stafford, J.
\newblock Fast, scalable approximations to posterior distributions in extended
  latent {Gaussian} models.
\newblock \emph{Journal of Computational and Graphical Statistics}, 32\penalty0
  (1):\penalty0 84--98, 2023.
\newblock \doi{10.1080/10618600.2022.2099403}.

\bibitem[Uria et~al.(2013)Uria, Murray, and Larochelle]{uria2013}
Uria, B., Murray, I., and Larochelle, H.
\newblock {RNADE}: The real-valued neural autoregressive density-estimator.
\newblock In \emph{Advances in Neural Information Processing Systems},
  volume~26, pp.\  2175--2183, 2013.
\newblock URL \url{https://arxiv.org/abs/1306.0186}.

\bibitem[Watanabe(2009)]{watanabe2009}
Watanabe, S.
\newblock \emph{Algebraic Geometry and Statistical Learning Theory}.
\newblock Cambridge University Press, Cambridge, 2009.

\bibitem[Wei et~al.(2023)Wei, Murfet, Gong, Li, Gell-Redman, and
  Quella]{wei2023singular}
Wei, S., Murfet, D., Gong, M., Li, H., Gell-Redman, J., and Quella, T.
\newblock Deep learning is singular, and that's good.
\newblock \emph{IEEE Transactions on Neural Networks and Learning Systems},
  34\penalty0 (12):\penalty0 10473--10486, 2023.

\bibitem[West(1993)]{west1993}
West, M.
\newblock Approximating posterior distributions by mixtures.
\newblock \emph{Journal of the Royal Statistical Society, Series B},
  55\penalty0 (2):\penalty0 409--422, 1993.
\newblock \doi{10.1111/j.2517-6161.1993.tb01911.x}.

\bibitem[Yao et~al.(2019)Yao, Pan, Ghosh, and Doshi-Velez]{yao2019quality}
Yao, J., Pan, W., Ghosh, S., and Doshi-Velez, F.
\newblock Quality of uncertainty quantification for {Bayesian} neural network
  inference, 2019.
\newblock arXiv:1906.09686.

\bibitem[Yu et~al.(2024)Yu, Hartmann, Williams Moreno~Sanchez, Girolami, and
  Klami]{yu2024}
Yu, H., Hartmann, M., Williams Moreno~Sanchez, B., Girolami, M., and Klami, A.
\newblock Riemannian {Laplace} approximation with the {Fisher} metric.
\newblock In \emph{Proceedings of the 27th International Conference on
  Artificial Intelligence and Statistics}, volume 238 of \emph{Proceedings of
  Machine Learning Research}, pp.\  820--828. PMLR, 2024.
\newblock URL \url{https://proceedings.mlr.press/v238/yu24a.html}.

\end{thebibliography}
\bibliographystyle{icml2027}
\clearpage
\onecolumn
\appendix
\section{Reproducing the construction}
\label{app:fit}

\paragraph{Datasets.}
Each dataset is generated by independent random streams for the prior draw $(b,a,w,u)$, the three uniform inputs, and the response errors. The first six datasets are noiseless; the remaining six have generation noise of standard deviation $0.06$. The two assumed observation precisions use identical observations. The exact random seeds and dataset-to-figure mapping are supplied with the reproduction data.

\subsection{Finding narrow sections}

At fixed $w$, set $v_i=\tanh(wx_i+u)$. If a network interpolates all three observations, subtracting the first equation from the other two eliminates $b$. Taking the ratio also eliminates $a$. This gives a useful way to locate narrow peaks. In addition to cuts near numerical modes, we place integration boundaries at finite solutions in $[-13,13]$ of
\begin{equation}
 \frac{v_2-v_1}{v_3-v_1}=\frac{y_2-y_1}{y_3-y_1}
              +\frac{\xi}{\sqrt{\alpha}\,|y_3-y_1|},
 \qquad \xi\in\{0,\pm1,\pm2,\pm4,\pm8,\pm12\}.
\end{equation}
We skip the ratio when $w=0$ or $|y_3-y_1|\leq10^{-12}$. The extra cuts supplement a uniform partition, so the method also integrates sections without an exact fit.

We use composite Gauss--Legendre quadrature in $u$ with successive pairs of maximum panel width and order $(0.5,8)$, $(0.25,12)$ and, if needed, $(0.125,16)$. We stop when the log mass changes by at most $0.0005$, the mean moves by at most $0.002$ finer standard deviations and the log standard deviation changes by at most $0.002$. We require agreement for all sections within 30 log units of the largest mass. All $24\times105$ sections passed. The integration interval limits the quadrature, while the fitted Gaussian densities extend over the real line.

\subsection{Fit, refine and interpolate}

\paragraph{Weighted fits.}
Let $c_i$ be quadrature coefficients, $p_i\propto c_i p_0(w,u_i)L(w,u_i)$ their normalized posterior weights and $s$ the conditional standard deviation. We center and scale $u$ before fitting. The minimum component standard deviation on this scale is $\min(1,\max(0.001,\max_{i:p_i>10^{-6}} c_i/s))$. This prevents a component from concentrating on a single integration node. Initializations include splitting the component with largest weight times variance at offsets of $0.7$ of its standard deviation and placing means at conditional quantiles. We allow up to 180 preliminary iterations on a reduced rule for large sections and 720 on the final rule, with a log score gain tolerance of $10^{-6}$. Two final starts reached the iteration limit. The fitted scores need not be global optima.

\paragraph{Midpoint test.}
Let $l,m,r$ be the left endpoint, midpoint and right endpoint of an interval of width $h$. Let $d_\ell=|\ell_m-(\ell_l+\ell_r)/2|$. For each cap $k\in\{1,2,3\}$, compare the local fit $g_{k,m}$ with two proposals $g$ at $m$, obtained by component matching and by averaging the two endpoint densities. With $\widehat{\E}_m$ denoting expectation under the midpoint quadrature weights, set
\begin{equation}
\begin{aligned}
 d_g&=\max_{k,g}\Big[\widehat{\E}_m\{\log g_{k,m}(u)-\log g(u)\}\Big]_+,\\
 S&=h\, e^{\max(\ell_l,\ell_m,\ell_r)}
 \max\!\left\{10^{-12},\,\min(d_\ell,10^5)+\min(d_g,10^5)+0.01h^2\right\}.
\end{aligned}
\end{equation}
We split the interval with greatest $S$. The average of endpoint densities is used only to assess the interval. The final fit always uses matched components. The shared construction needed between $209{,}335$ and $228{,}056$ collapsed density evaluations per target, below the fixed limit of $650{,}000$.

\paragraph{Matching and normalization.}
Merge identical components and pad with zero weights. Among permutations pairing the most positive-weight components with one another, minimize the sum over pairs of
$|\omega-\omega'|+\min(\omega,\omega')[(\mu-\mu')^2+(s-s')^2]/V$,
where $V$ is the variance of the equally weighted mixture of the endpoint laws, floored at $10^{-12}$. A zero-weight partner inherits the mean and scale of its active partner. For $\Delta=\ell_r-\ell_l$, the unnormalized interval mass is $h\,e^{\ell_l}(e^\Delta-1)/\Delta$, with the ratio equal to one at zero. We choose an interval in proportion to this mass and invert its conditional cumulative distribution.

\clearpage
\section{Checking posterior and predictive accuracy}
\label{app:eval}

Throughout the appendices, numerical intervals and agreement checks compare integration rules, resolutions and independent samples. They describe numerical precision; none of them is a certified error bound, and none can detect a mode missed by every rule.

\subsection{From a box integral to a full-support diagnostic}

Let $D=[0,R]\times[-R,R]$, $Z_D=\int_D p_0L$, $a=\pi(D)$ and $\pi_D=\pi(\cdot\mid D)$. The model in Eq.~\eqref{eq:network} is monotone in $x$ for every parameter draw. Write $r_*^2$ for the minimum squared distance from the ordered response vector to either the nondecreasing or the nonincreasing cone. Every conditional likelihood, omitting the common observation constant, is at most $L_*=\exp(-\alpha r_*^2/2)$. Integrating over $\beta$ preserves this bound. The prior probability outside $D$ is at most $4\Phi(-R)$ by the union bound, where $\Phi$ is the standard normal distribution function. It follows that
\begin{equation}
 1-a\leq\frac{\delta}{1+\delta},\qquad
 \delta=\frac{4\Phi(-R)L_*}{Z_D},\qquad
 \log\frac{\pi}{q_K}\leq\log\frac{L_*}{\epsilon Z_D}.
\end{equation}
The last inequality follows from Eq.~\eqref{eq:prior} and $Z\geq Z_D$. Splitting the KL integral over $D$ and its complement gives
\begin{align}
 \KL(\pi\|q_K)
 &=a\,\KL(\pi_D\|q_K)+a\log a+\int_{D^c}\pi\log(\pi/q_K)\\
 &\leq\KL(\pi_D\|q_K)+
 \underbrace{\frac{\delta}{1+\delta}\log\frac{L_*}{\epsilon Z_D}}_{T(Z_D)} .
\end{align}
This inequality uses exact integrals. In the experiment we estimated the evidence with two reference rules, one based on adaptive Cartesian integration and the other on nested quadrature with cuts near small residuals. We also evaluated the KL integral at two resolutions aligned to the fitted grid. In these rules the maximum widths and orders $(h_w,n_w,h_u,n_u)$ were $(0.0625,8,0.5,10)$ and $(0.03125,12,0.25,16)$. We added boundaries at component means and one, three and six standard deviations to each side. These are refinements of the same rule. All 24 targets used $R=9$ and passed at the first pair of resolutions. With thresholds of $0.003$ and $0.008$ nat instead of $0.005$, the posterior pass counts in Table~\ref{tab:main} would be 14 versus 24 and 22 versus 24 for two and three components.

Let $D_1,D_2$ denote the two box KL estimates for a candidate and let $\log\widetilde Z_D$ be the smallest of the numerical log evidences minus $0.001$. We used
\begin{equation}
 \tau=\max\{0.0002,\,0.02\max(|D_1|,|D_2|)\},\qquad
 \Dscore=\max\{0,\max(D_1,D_2)+\tau\}+T(\widetilde Z_D).
\end{equation}
We required a log evidence range at most $0.001$, estimated tail probability at most $10^{-4}$, and agreement of the two box KL values within $\tau$. The same agreement check applied to the core alone with its own allowance. On the 48 final fits the largest absolute change in box KL was below $2.7\times10^{-8}$ nat and the largest estimated tail contribution was below $4.3\times10^{-9}$ nat. Neither is a bound on errors common to both rules.

\subsection{Predictive sampling}

For each candidate we drew two batches of $131{,}072$ independent samples. Each of the two reference rules supplied $524{,}288$ samples using its quadrature masses. Candidate streams were paired across component caps and separate from reference streams. All draws used Eq.~\eqref{eq:restore}. For the projection check we drew four rows of five independent standard normals with NumPy's \texttt{default\_rng} seeded by 14001 and normalized each row to unit length.

For each candidate batch and reference rule we evaluated
\begin{equation}
 \widehat W_1=\frac{1}{M s_{\rm ref}}\sum_{j=1}^{M}
 \left|\widehat F^{-1}\big((j-1/2)/M\big)-\widehat H^{-1}\big((j-1/2)/M\big)\right|,
 \qquad M=2048,
\end{equation}
where $\widehat F$ and $\widehat H$ are the empirical distribution functions of a scalar output and $s_{\rm ref}$ is its pooled reference standard deviation. Each of the four comparisons had to meet the group mean and maximum tolerances in Section~\ref{sec:evaluation}. For the difference between candidate batches the limits were $0.02$ and $0.05$. For the change in distance when doubling $M$ from 1024 to 2048 the limits were $0.003$ and $0.008$. These checks address sampling and quantile resolution separately.

\clearpage
\section{Geometry and conditional fidelity}
\label{app:charts}

\subsection{The role of the coordinate system}

In the exploratory comparison, each choice of coordinates has access to the numerical posterior on the same physical box $[0,13]\times[-13,13]$. Let $c$ be the posterior mean in the folded plane, $e_1$ the leading covariance eigenvector and $e_2$ its rotation by $90$ degrees. We chose the sign of $e_1$ to make its first coordinate nonnegative. We used the first quadrature reference for these quantities. For the curved alternative we located conditional modes on 49 straight sections at the midpoints of equal-probability bins of the projection onto $e_1$. We fit one quadratic $f(t)=At^2+Bt+C$ to the modal offsets in the $e_2$ direction. The regression uses standardized $t$ with squared coefficient penalties $10^{-4}$ on the quadratic term and $10^{-12}$ on the other two terms.

Write $\gamma(t)=c+te_1+f(t)e_2$, $m=f'(t)$ and $d=\sqrt{1+m^2}$. The normal map and its Jacobian are
\begin{equation}
 F(t,z)=\gamma(t)+z\,\frac{-me_1+e_2}{d},\qquad J(t,z)=d-\frac{2Az}{d^2}.
\end{equation}
Normals can intersect. To count each point once, retain the part for which $\gamma(t)$ is its unique nearest point up to null boundaries. Indeed, for any $h\ne 0$,
\begin{equation}
 \|F(t,z)-\gamma(t+h)\|^2-\|F(t,z)-\gamma(t)\|^2
 =h^2\left[1+(m+Ah)^2-2Az/d\right].
\end{equation}
We intersect $2Az/d<1$ with the physical box. This covers the plane inside the box up to boundaries of measure zero. The straight principal axis uses $f=0$.

We integrate the transformed density $\pi_D(F(t,z))J(t,z)$ over each valid section to obtain its marginal in $t$. This removes the need to estimate that marginal from 105 sections. We first fit an ordinary Gaussian or mixture to the conditional quadrature weights and normalize the resulting density over the valid interval. The score uses the positive part of the conditional KL estimate after truncation, the numerical allowance, a penalty $-\log(1-\epsilon)$ for adding prior mass, and a tail term. It therefore differs from the direct evaluation of Eq.~\eqref{eq:prior} in the main experiment. We check agreement of predictions between resolutions within $0.005$ in group mean and $0.012$ in maximum standardized $W_1$. Table~\ref{tab:oracleDetail} reports the separate decisions.

\begin{table}[h]
\centering
\caption{Separate counts for each check in the exploratory experiment. All columns use the same 24 targets. The last two columns give the numerical posterior score for fits with up to three components, in $10^{-3}$ nat.}
\label{tab:oracleDetail}
\begin{tabular}{@{}lrrrrrrrr@{}}
\toprule
 &\multicolumn{3}{c}{$K=1$}&\multicolumn{3}{c}{$K\leq3$}&\multicolumn{2}{c}{$K\leq3$ score}\\
\cmidrule(lr){2-4}\cmidrule(lr){5-7}\cmidrule(l){8-9}
Sections & KL & Predictions & Both & KL & Predictions & Both & Median & Largest\\
\midrule
Fixed $w$ & 9 & 15 & 9 & 24 & 24 & 24 & 0.413 & 2.016\\
Principal axis & 11 & 16 & 11 & 20 & 24 & 20 & 0.393 & 25.142\\
Quadratic curve & 11 & 16 & 11 & 20 & 24 & 20 & 0.424 & 21.625\\
\bottomrule
\end{tabular}
\end{table}

\subsection{Refitting on bounded sections}

To test the effect of truncation, we refit the four low-precision targets on which both adapted coordinates missed the KL tolerance. The objective includes the truncation normalizer and admits the log-linear limit of a concave quadratic log density on a bounded interval. At the three-component cap, each adapted coordinate recovers one posterior success; the other three remain above the tolerance. The fixed axis meets both criteria on all four.

Across four datasets, three coordinate systems and three component caps, 17 of 36 predictive comparisons were inconclusive under the check between resolutions. All 17 involved adapted coordinates. Sampling on a bounded section uses rejection, so two resolutions can consume different numbers of random draws even with the same seed. We retain the original unresolved decisions. Such a discrepancy alone cannot distinguish an integration error from Monte Carlo variation.

\clearpage
\section{Reference-assisted expressivity experiment}
\label{app:oracle}
The reference-assisted comparison uses an exploratory set and a separate replication set of twelve datasets each. The replication and construction sets each contain six noiseless datasets and six with generation noise of standard deviation $0.06$, using the input intervals and observation precisions in Section~\ref{sec:evaluation}. The exploratory set reuses previously studied datasets; neither it nor the replication set is part of the construction test. The replication fixes $s=w$ without selection of angles or datasets by performance. Dataset generation seeds and identities are supplied with the reproduction data.

The target is normalized on $[0,13]\times[-13,13]$. The numerical longitudinal quadrature masses are shared by the three families. For each quadrature section, a Gaussian uses the conditional moments, and weighted EM fits mixtures with caps of two and three using splitting and quantile starts, retaining the inherited solution if it scores better. The Gaussian kernels are defined on the real line, and the longitudinal masses are a discrete quadrature rule for predictive sampling. The resulting integrated conditional KL is a diagnostic of local representations, not the global KL of the discrete longitudinal sampling law. There is no interpolation or full-support defense in this experiment.

The quadrature comparison uses four composite rules with maximum longitudinal panel widths and orders $(0.25,6)$, $(0.125,8)$, $(0.0625,10)$ and $(0.03125,12)$. Resolution checks include evidence, moments, tails and KL, with an allowance $\max(0.0002,0.02\max(|D_1|,|D_2|))$ for the two KL estimates. A joint pass requires the descriptive upper endpoint to be at most $0.005$ nat, and all predictive checks to pass. Predictions use two independent batches of 131,072 draws, with the same 18 outputs and tolerances as in Section~\ref{sec:evaluation}; additional checks compare predictive distances across numerical levels. Three targets per family require finer panels of widths $0.015625$ and $0.0078125$ at order 12. Table~\ref{tab:expressivity} includes these targets under the same tolerances.

\paragraph{Direct check of the construction experiment.}
For the twelve datasets used to test the continuous construction, we also compute box KL with a Cholesky calculation of the collapsed likelihood in observation space and a different quadrature rule with cuts aligned to the stored longitudinal grid. Across the 96 core and defended box integrals, the largest absolute discrepancy with the recorded finer-rule values was at most $7.72\times10^{-11}$ nat. The two calculations share the fitted candidates, so they cannot detect errors common to both.

\section{Decomposing the error of a single Gaussian section}
\label{app:gaussian}
Assume the integrals are finite, the conditional covariance $C(s)$ is positive definite, and the Gaussian approximation has unrestricted transverse support. For $q(s,z)=r(s)\Normal(z;m(s),V(s))$, combining Eqs.~\eqref{eq:chain} and~\eqref{eq:gaussianprojection} yields
\begin{align}
 \KL(\pi\|q)={}&\KL(\rho\|r)+\E_\rho\left[\KL\big(p(\cdot\given s)\|\Normal(\mu(s),C(s))\big)\right]\\
 &+\frac12\E_\rho\left[(m-\mu)^\top V^{-1}(m-\mu)\right]\\
 &+\frac12\E_\rho\left[\operatorname{tr}(V^{-1}C)-d+\log\det V-\log\det C\right].
\end{align}
The four terms measure longitudinal mass error, residual non-Gaussianity, center error, and covariance error, respectively. For the last term, the eigenvalues $\lambda_i>0$ of $V^{-1/2}CV^{-1/2}$ give contributions $\lambda_i-1-\log\lambda_i\geq0$. The conditional Gaussian projection therefore attains the minimum over all choices of $m,V$ for fixed coordinates. This identity is a consequence of Gaussian moment matching and the KL chain rule. It need not hold in the displayed form for a Gaussian normalized on a bounded interval, where the truncation normalizer changes the objective. It also does not identify the optimal projection onto a mixture family.

\section{Two-dimensional transverse distributions}
\label{app:multivariate}

\subsection{Model and integrated conditional comparison}
Four development datasets use independent generating networks drawn from the standard normal prior for $(b,a,w,u,v)$, with one input in each of the four quadrants (coordinate intervals $[-1.75,-0.75]$ and $[0.75,1.75]$). Two datasets have noiseless responses and two have generation noise of standard deviation $0.06$. Exact dataset seeds and identifiers are supplied with the reproduction data. Each is evaluated at $\alpha=512$ and $32768$ using the same observations. The symmetry $(w,u,v,a)\mapsto(-w,-u,-v,-a)$ permits folding to $w\geq0$. We use $s=w$ throughout, without adapting a centerline. The collapsed likelihood and exact restoration of the linear parameters are as in Eqs.~\eqref{eq:restore}--\eqref{eq:collapsed}, with the new design matrix.

The reference uses two independently adapted Student-$t$ mixture proposals, each with $2^{20}$ new IID draws, and checks evidence and moments against cubature. All eight references passed these checks. For the integrated comparison we condition these proposals on $w$ and use composite Gauss--Legendre quadrature on $[0,10]$ (120, 200 or 280 nodes). Fit budgets are $8192$, $16384$ and $32768$ importance draws per section; independent evaluation budgets are $32768$, $65536$ and $131072$. Full-covariance mixtures use weighted EM with three starts per cap, and the lower-cap fit remains a candidate. Evaluation proposals include the frozen fitted candidates to reduce variance. The integrated conditional KL is $\E_{\pi(w\mid 0\leq w\leq10)}\KL(p(\cdot\mid w)\|g(\cdot\mid w))$, not the KL of a globally normalized continuous approximation. We use the nonnegative-integrand identity $\KL(p\|g)=\int[p\log(p/g)-p+g]$ with importance-estimated section normalizers. The resulting estimator is not exactly unbiased; we use independent evaluation, uncertainty estimates, and agreement across levels as numerical checks. A separate cubature with an alternative likelihood evaluation checked the integrated values at two prespecified targets. Both comparisons meet the numerical agreement checks. They share the longitudinal nodes and fitted candidates.

\paragraph{Analytic covariance control.} For a conditional covariance $C$ and diagonal projection $D=\operatorname{diag} C$, moment matching and Eq.~\eqref{eq:gaussianprojection} give
\begin{equation}
 \KL(p\|\Normal(\mu,D))-\KL(p\|\Normal(\mu,C))
 =\tfrac12\log(\det D/\det C)=-\tfrac12\log(1-r_w^2),
\end{equation}
where $r_w$ is the conditional correlation of $u$ and $v$ at $w$.
This equality holds for nonsingular $C$ on unrestricted transverse Gaussian support, assuming finite KL. Averaging over the same longitudinal marginal gives the integrated contrast for the exact projections. The empirical identity on a single weighted rule is exact up to numerical precision; fitted projections evaluated on an independent rule need only agree approximately.

\begin{table}[h]
\centering\small
\caption{Integrated conditional KL across eight development targets. The median and largest fine-rule estimates include unresolved values. The last three columns count resolved successes, resolved failures and inconclusive KL decisions at the stated tolerance.}
\label{tab:multiIntegrated}
\begin{tabular}{@{}lrrrrr@{}}
\toprule
Conditional family & Median KL & Largest KL & Pass & Fail & Inconclusive \\
\midrule
Diagonal Gaussian & 0.40154 & 2.79301 & 0 & 6 & 2 \\
Full Gaussian & 0.139641 & 0.763393 & 1 & 5 & 2 \\
Joint mixture, $K\leq2$ & 0.0396482 & 0.265945 & 1 & 5 & 2 \\
Joint mixture, $K\leq3$ & 0.0122939 & 0.131054 & 1 & 3 & 4 \\
Joint mixture, $K\leq4$ & 0.00556456 & 0.0724445 & 1 & 1 & 6 \\
\bottomrule
\end{tabular}

\end{table}

Predictions of these reference-assisted joint candidates use discrete longitudinal quadrature masses. Two batches of 131,072 draws per candidate are compared with the two importance-weighted reference batches on 32 scalar quantities: latent and noisy values on the four observed inputs, nine fixed grid inputs, and three projections of the nine grid values, giving six groups. The reference scale is floored at 0.05; group thresholds are as in Section~\ref{sec:evaluation}. The quantile rule uses 4096 midpoint quantiles (refined from 2048), and the across-level group mean and maximum tolerances are 0.005 and 0.015. Separate random streams for longitudinal position, component, transverse normal, linear parameters and observation noise are paired across levels, with independent reference streams. For the three- and four-component caps, predictive success was confirmed on seven of seven and six of six evaluable targets, respectively. The unresolved numerical decisions in Table~\ref{tab:multiIntegrated} are retained, including failures of the lower-level importance diagnostics and changes in fitted KL across levels. Neither these fits nor the subsequent local hierarchy are claims of global EM optimality.

\subsection{Local joint and hierarchical fits}
For each target we fix the 5th, 25th, 50th, 75th and 95th percentiles of the pooled, weighted reference $w$ distribution before fitting. A separately retained, previously examined section checks reproducibility but does not enter the quantile counts. All local targets use $p_D(u,v\mid w)$ normalized on $D=[-9,9]^2$. The joint Gaussian candidates have support $\R^2$; the fitted scalar kernels have support $\R$. The reference marginal of $u$ has support $[-9,9]$. The decomposition in Eq.~\eqref{eq:hierarchy} therefore measures the box-target conditional KL, not a full-support global KL. Quantile sections are diagnostics, not longitudinal quadrature nodes. We do not aggregate their errors as an integrated KL.

The joint candidates use 32,768 new importance-weighted draws, four initializations per cap up to eight and at most 600 EM iterations. They are fixed before quadrature evaluation and across integration levels. For the hierarchies, scalar mixtures are fitted by weighted EM, using distinct quadrature rules for adjustment and scoring. We use common partitions on each axis, with pilot importance quantiles and uniform safety panels; two levels are mandatory, with a third if needed. In the reference-marginal comparisons, the outer scalar density is the evaluation-rule marginal; otherwise, it is a separately fitted mixture. Inner conditionals are fitted at the evaluation outer nodes using a different inner quadrature rule. This is intentionally a dense reference-assisted experiment, with no interpolation across inner nodes. It tests attainable local fidelity, not a deployable density estimator. Importance and an alternative collapsed likelihood calculation check the joint fits. For the joint mixtures with caps one and four, three section-level decisions remain unresolved because importance sampling and quadrature disagree. All hierarchical decisions are resolved (Table~\ref{tab:localDetail}).

\begin{table}[h]
\centering\small
\caption{Local results across the 40 preselected quantile sections. Medians are descriptive fine-rule KL estimates, including unresolved values. Pass/fail/unknown counts use the prespecified diagnostic upper score, not the median.}
\label{tab:localDetail}
\begin{tabular}{@{}llrrrr@{}}
\toprule
Family & Order & Pass & Fail & Unknown & Median KL (nat) \\
\midrule
Joint, $K=1$ & -- & 10 & 28 & 2 & 0.126964 \\
Joint, $K\leq4$ & -- & 18 & 21 & 1 & 0.00508615 \\
Joint, $K\leq6$ & -- & 25 & 15 & 0 & 0.00216422 \\
Joint, $K\leq8$ & -- & 32 & 8 & 0 & 0.00196341 \\
Exact marginal, one inner Gaussian & $u\to v$ & 19 & 21 & 0 & 0.00530021 \\
Exact marginal, one inner Gaussian & $v\to u$ & 19 & 21 & 0 & 0.00523364 \\
Exact marginal, inner cap 2 & $u\to v$ & 37 & 3 & 0 & 0.000312597 \\
Exact marginal, inner cap 2 & $v\to u$ & 34 & 6 & 0 & 0.000238478 \\
Marginal cap 2, inner cap 1 & $u\to v$ & 10 & 30 & 0 & 0.0214505 \\
Marginal cap 2, inner cap 1 & $v\to u$ & 10 & 30 & 0 & 0.0236267 \\
Marginal cap 3, inner cap 2 & $u\to v$ & 32 & 8 & 0 & 0.00227479 \\
Marginal cap 3, inner cap 2 & $v\to u$ & 24 & 16 & 0 & 0.00302486 \\
\bottomrule
\end{tabular}

\end{table}

\begin{figure}[h]
\centering
\includegraphics[width=.78\textwidth]{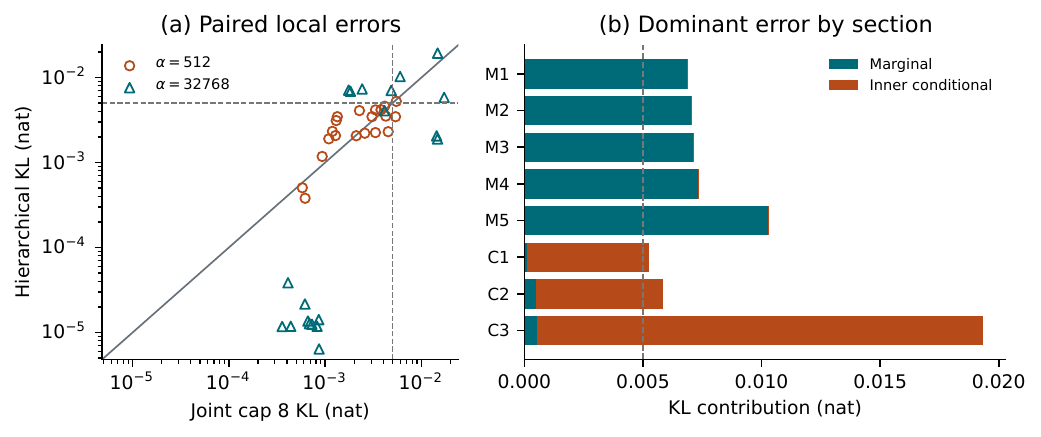}
\caption{Local comparisons of joint mixtures (cap eight) and fitted hierarchies (outer cap three, inner cap two). Left: points are the 40 preselected sections; the diagonal denotes equal fine-rule KL, and dashed lines mark the nominal 0.005 threshold (actual decisions also include allowances). Right: the marginal and conditional contributions in the eight sections where the $u\to v$ hierarchy did not meet the numerical criterion. The eight sections are grouped by their dominant error, with labels M (marginal) and C (inner conditional); the numbering identifies plotted sections only. The mapping to individual records is supplied with the reproduction data.}
\label{fig:multiDiagnostic}
\end{figure}

The paired comparison separates complementary successes from differences in error magnitude. Of the 40 sections, 29 meet the tolerance under both representations, three only under the joint mixture, three only under the fitted hierarchy, and five under neither. The numerical contrast favors the hierarchy on 15 sections and the joint mixture on 14, with 11 inconclusive. At one difficult high-precision target, none of the five quantile sections meets the threshold under the joint cap-eight mixture, compared with two under the fitted hierarchy and three under the hierarchy with a reference marginal. These comparisons do not establish a preferred coordinate order on unseen targets or a cost advantage for either family.

\subsection{Selective enrichment of the hierarchical factors}
\label{app:selective}
The eight sections that miss the tolerance under the fitted $u\to v$ hierarchy (marginal cap three, inner cap two) form a retrospective diagnostic set. Three successful sections provide controls. The baseline fits and the joint eight-component mixtures are fixed. We compare further EM optimization at the original caps with marginal enrichment (cap six), inner enrichment (cap three), and enrichment of both factors. The marginal-only and inner-only alternatives each share the unchanged factor with the additional-optimization control. This isolates the two terms of Eq.~\eqref{eq:hierarchy}. Component caps are maxima, not required counts.

The target and support conventions are unchanged. Fits use the final two quadrature resolutions. Three starts per cap use refinement, splits and quantile initializations, with up to 1800 EM iterations per marginal start and 600 per inner start. The original and lower-cap fits remain eligible on the fitting rule. Inner fitting and scoring use distinct quadrature rules, with separate fits at every outer evaluation node and no interpolation. This diagnostic inherits the reference and joint-fit checks; it uses no new importance draws or predictions.

For each new fit, write $D_0,D_1$ for the two total KL estimates. The descriptive upper score is $\max(0,D_0,D_1)+\max(0.0002,0.02\max(|D_0|,|D_1|))$. Approval requires a resolved evaluation and an upper score at most 0.005. We require stability of each KL term within $\max(0.0004,0.025\max(|D_0|,|D_1|))$ with the corresponding term's values, nonnegativity up to $10^{-8}$, and reference, skipped-mass and variance-floor checks. We also require the outer probability mass of nodes whose numerical local conditional KL is below $-10^{-8}$ to be no more than $10^{-7}$ on both levels. Contrast allowances are at least the sum of the two individual allowances. The original joint and hierarchical decisions and allowances are preserved.

\begin{table}[h]
\centering\small
\caption{Selective enrichment by dominant error. Entries count sections meeting the numerical KL tolerance; parentheses report inconclusive cases. The three successful hierarchy sections are controls. Ordered caps refer to the marginal and inner mixture, respectively. The last row chooses the enriched factor retrospectively using the reference decomposition; it is not an independently evaluated selection rule.}
\label{tab:selective}
\begin{tabular}{@{}lrrr@{}}
\toprule
 & Marginal-limited & Conditional-limited & Controls \\
Representation & ($n=5$) & ($n=3$) & ($n=3$) \\
\midrule
Joint mixture (cap 8) & 3/5 & 0/3 & 2/3 \\
Original hierarchy (3,2) & 0/5 & 0/3 & 3/3 \\
Additional optimization (3,2) & 0/5 & 0/3 & 3/3 \\
Marginal enrichment (6,2) & 5/5 & 0/3 & 3/3 \\
Inner enrichment (3,3) & 0/5 (3?) & 3/3 & 3/3 \\
Both factors enriched (6,3) & 2/5 (3?) & 3/3 & 3/3 \\
\midrule
Reference-informed selective enrichment & $5/5$ & $3/3$ & -- \\
\bottomrule
\end{tabular}

\end{table}

The response to enrichment depends on the source of error (Table~\ref{tab:selective}). In the five marginal-dominated sections, marginal enrichment reduces the marginal KL from 0.00688--0.01025 to 0.00017--0.00037 nat. In the three inner-dominated sections, inner enrichment reduces the conditional term from 0.00513--0.01879 to 0.00068--0.00313 nat. The contrasts against the additional-optimization control favor the appropriate enrichment in all eight sections. Additional optimization alone resolves none; its difference from the original fit is inconclusive in each. This supports a capacity explanation for these fits without establishing global optima at the original caps.

Three marginal-dominated sections are inconclusive under inner-only and under simultaneous enrichment. In each, the coarse rule fails the negative-KL check above: nodes with negative local KL carry up to $3.79\times10^{-6}$ of the outer mass, against the limit of $10^{-7}$. The fine rule passes it. Marginal-only enrichment succeeds on all three. The six inconclusive evaluations remain in the aggregate counts. The individual 66 evaluations, including all numerical decisions and error components, are supplied in the reproduction data. No new integrated KL or predictive fidelity follows from these local comparisons.

Inner fitting and scoring account for 3,461 of 3,953 summed section-processing seconds and the diagnostic uses $8.37\times10^8$ collapsed density evaluations. So neither the number of resolved sections nor the component cap says anything about efficiency at matched cost.

\subsection{Allocation of capacity under longitudinal integration}
\label{app:capacity}
We use three high-precision development targets, namely a control with small errors, a target with predominantly marginal error, and one with predominantly inner conditional error. The development set is not an independent confirmation. All candidates share the longitudinal marginal of the target conditioned on $[0,10]\times[-9,9]^2$. The scalar Gaussian kernels and joint mixtures are normalized on their full transverse spaces. At each longitudinal node we fit the marginal to caps three and six, and the inner conditional to caps two and three. Lower-cap fits remain candidates at the higher cap. The marginal uses three starts with at most 1800 EM iterations per start; inner fits use three starts with at most 600 iterations. The joint fit uses 32,768 weighted IID draws, caps up to eight and four starts. The adaptive choices use only the lower-cap KL estimated on the fitting rule (threshold $0.002$ nat for each factor), before scoring on distinct rules. Inner conditionals are fitted directly at quadrature nodes; no interpolation across $u$ or $w$ is used. All caps are fitted in this diagnostic, so fewer active components do not imply a shorter fitting time.

The longitudinal integration uses four panels with nested Gauss--Kronrod rules of orders 7 and 15, hence 60 distinct nodes per target. Panel selection uses reference quantiles and mass/moment checks against independent cubature. Transverse integrations use two distinct resolutions and an alternative likelihood formula; joint fits are also checked by independent importance sampling. We integrate the conditional KL and its marginal and inner terms in all four combinations of longitudinal and transverse resolution. The tolerance for the KL differences is $\max(0.0004,0.025|D|)$, taking the larger magnitude in each comparison. We require agreement of evidence and moments, small numerical negative-KL and variance-floor masses, and unresolved longitudinal mass and its observed absolute contribution at most $10^{-4}$. The numerical upper score uses the larger estimates, local integration allowances and longitudinal discrepancies. 

Some very narrow Gaussian components require finer evaluation quadrature, and importance precision must be checked separately from quadrature. We refine the evaluation at the nodes needed to bring the unresolved mass below the threshold, retaining the frozen fits and original longitudinal weights. The seven selected nodes account for the unresolved mass except for at most $2.83\times10^{-5}$ in any candidate. The remaining unknown nodes are included in the numerical integrals. As a sensitivity check, we also refit the flagged inner conditionals on a more finely resolved rule. The largest change in integrated KL is $1.15\times10^{-6}$ nat and no decision changes. Table~\ref{tab:hierarchyIntegrated} reports the frozen-model results, not the retrospectively refitted variant. The evaluation refinement does not change any selection of capacity.

The descriptive upper scores for the adaptive hierarchy are $0.0002104$, $0.0004696$, and $0.001594$ nat. The fixed marginal-enriched hierarchy also passes all three targets, with an upper score of $0.004564$ on the inner-limited target. Relative to full enrichment, the adaptive rule leaves a resolved excess of about $0.00057$ nat on that target. The fixed and adaptive hierarchies are fitted at dense inner nodes with common numerical longitudinal mass. We do not interpret the count of successes as an efficiency comparison, nor as evidence that the same threshold will generalize to unseen datasets or higher transverse dimensions.

\begin{table}[h]
\centering\small
\caption{Integrated conditional KL ($10^{-3}$ nat) on three development targets, with common reference longitudinal mass. The columns are the targets: a control with small errors, one limited by the marginal and one limited by the inner conditional. Ordered caps refer to the marginal and inner mixtures; the asterisk denotes failure of the descriptive upper-score tolerance (0.005 nat). All decisions are numerically resolved.}
\label{tab:hierarchyIntegrated}
\begin{tabular}{@{}lrrr@{}}
\toprule
Family & Control & Marginal & Inner \\
\midrule
Joint, $K\leq8$ & 0.69 & 2.47 & 13.69$^{*}$ \\
Fixed (3,2) & 0.010 & 6.75$^{*}$ & 6.94$^{*}$ \\
Marginal (6,2) & 0.008 & 0.26 & 4.34 \\
Inner (3,3) & 0.008 & 6.68$^{*}$ & 3.37 \\
Both (6,3) & 0.005 & 0.18 & 0.78 \\
Adaptive & 0.010 & 0.25 & 1.34 \\
\bottomrule
\end{tabular}

\end{table}

\section{Continuous hierarchical construction and numerical evaluation}
\label{app:continuous}

\subsection{Interpolation and independent draws}
The core uses a log-linear normalized longitudinal marginal, with analytic integration and inverse CDF on each interval. At a fixed $w$, both scalar factors are Gaussian mixtures at fitted nodes. To evaluate the inner factor between adjacent $u$ nodes, apply Eq.~\eqref{eq:aligned} to those densities, extending the endpoint law outside the fitted $u$ range. For an intermediate longitudinal coordinate, evaluate the outer scalar marginal by Eq.~\eqref{eq:aligned}; the corresponding endpoint coordinates are $u_i=m_i+(s_i/s_t)(u-m_t)$. Evaluate the inner conditional at each $(w_i,u_i)$ and align their means and standard deviations in $v$ by the same formula. The product of the two interpolated scalar laws is normalized. Drawing first $w$, then choosing an endpoint and sampling its outer mixture followed by the affine map gives $u$; drawing from the interpolated inner factor by the corresponding independent choice gives $v$. The hierarchy does not require the endpoint choices for the two factors to agree. The defensive prior and exact restoration of $(b,a)$ and sign complete independent draws in the original parameter space. No MCMC or SMC is used.

\subsection{Effect of alignment and grid resolution}
On three high-precision development targets, direct interpolation gives KL values of $1.3733$, $0.5025$ and $0.00377$ nat. Aligning the moving peaks gives $0.05385$, $0.00143$ and $0.00157$ nat. On the first target, a finer mass grid alone reduces the aligned error to $0.00281$ nat. With adaptive mass and shape refinement the three errors are $0.000287$, $0.000391$ and $0.001506$ nat. These targets informed the choice of interpolant and are excluded from both test cohorts.

The constructor starts with 65 sections, each with 65 inner nodes. Auxiliary importance proposals, mode searches and local curvature place integration cuts; Gauss--Legendre rules estimate the mass and fitting weights. The marginal caps are 3 and 6, and the inner caps 2 and 3. The lower-cap training KL threshold is 0.002 nat in each factor. Both capacities are fitted. The mass grid retains the initial sections and midpoints; it refines intervals according to their normalized absolute mass defect, up to 257 knots in this initial mass refinement. A separate shape refinement prioritizes the positive estimated marginal or inner KL weighted by the mass of the probe, adds or refits at most 64 sections, and allows up to 129 inner nodes in newly fitted sections. New probes also update the mass grid. Both fixed-cap refined variants use the grid selected by the adaptive variant. A final probe pass tests the saved density without refitting. The numerical diagnostics compare mass grids, evidence, integrated conditional shape and the mass associated with unstable quadrature. They require a mass KL proxy at most 0.0015 nat, log evidence change at most 0.002, shape proxy at most 0.0025 nat, and unresolved mass proxy at most $10^{-4}$. Negative numerical KL estimates are also checked. At unstable probes, we check the integral with finer panels and higher quadrature orders, keeping the fit fixed. These checks do not certify the absence of missed modes.

\subsection{Reference accuracy in the first cohort}
The first cohort comprises eight networks drawn from the prior, with the input design of Appendix~\ref{app:multivariate} and $\alpha=32768$. The seven candidate laws per dataset were fixed independently of the reference. The prespecified evaluation with two batches of $2^{20}$ importance samples per dataset yields three joint passes, one failure and four inconclusive outcomes. It misses the stated goal of eight joint passes with eight successful internal diagnostics. Three references lack the required weight or evidence precision. For a fourth dataset, the probability bound outside the evaluation box is uninformative.

The reported first-cohort comparison uses a retrospective numerical refinement. All fits, datasets and tolerances remain fixed. The three imprecise references use independent Student-$t$ proposals adapted to additional sections, with $2^{22}$ final draws per replicate on two datasets and $2^{21}$ on the third. The five other references retain their original samples. All eight satisfy the reference criteria. For all methods, the evaluation domain expands from $[0,10]\times[-9,9]^2$ to $B=[0,16]\times[-16,16]^2$. This leaves the support of the fitted laws unchanged. With the constant noise factor omitted, the collapsed likelihood is bounded by one. The tail probability is therefore at most $6\Phi(-16)/Z_B$ for exact box evidence $Z_B$. Substituting the estimated evidence gives a tail estimate of about $5.7\times10^{-13}$ in the problematic case.

Forward KL compares the posterior conditioned on $B$ with the full candidate density. The evaluation proposal gives half its mass to the reference proposal and half to a uniform mixture of the seven candidates. The two independent KL batches contain $2^{18}$ draws each, with a prespecified increase to $2^{20}$ if needed for numerical precision. Prediction uses the 32 quantities of Appendix~\ref{app:multivariate}, 4096 quantiles and two independent batches of $2^{17}$ candidate draws. All posterior and predictive decisions for the seven fits on each dataset are resolved.

\begin{table}[h]
\centering\small
\caption{All eight adaptive fits, in dataset order. Shape is the pre-reference numerical estimate of the integrated sum of the two transverse KL terms. Cost counts collapsed density and density-gradient points, including base fitting, refinement and diagnostic reassessment.}
\label{tab:continuousCases}
\begin{tabular}{@{}rrrrrrr@{}}
\toprule
Dataset & KL & Descriptive interval & Shape & Diagnostic & Predictive & Cost ($10^9$) \\
\midrule
1 & 0.001094 & [0.000889, 0.001298] & 0.001148 & pass & pass & 0.700 \\
2 & 0.000400 & [0.000200, 0.000601] & 0.000922 & pass & pass & 0.928 \\
3 & 0.199144 & [0.191331, 0.206956] & 0.203743 & fail & fail & 10.351 \\
4 & 0.001338 & [0.001137, 0.001539] & 0.001347 & pass & pass & 0.884 \\
5 & 0.000466 & [0.000264, 0.000668] & 0.000502 & pass & pass & 0.741 \\
6 & 0.008469 & [0.007880, 0.009057] & 0.008858 & fail & pass & 1.731 \\
7 & 0.000073 & [0.000000, 0.000274] & 0.000083 & pass & pass & 2.338 \\
8 & 0.001715 & [0.001499, 0.001931] & 0.001740 & pass & pass & 1.220 \\
\bottomrule
\end{tabular}

\end{table}

The internal diagnostics flag both posterior failures (Table~\ref{tab:continuousCases}). In the largest failure the two shape terms are approximately 0.191 and 0.013 nat, while the mass KL proxy is $6.4\times10^{-5}$ nat. This split is an internal estimate made before the reference was available. The second failure has a shape proxy of 0.00886 nat. The richer fixed-cap hierarchy attains six joint successes as well; its median KL is smaller and its stored parameter count is larger. The fixed-cap contrasts do not establish a computational advantage for adaptation. The shared construction, including reassessment, uses about $18.9\times10^9$ density evaluations across eight targets. This is a substantial cost even in three collapsed dimensions.

\begin{table}[h]
\centering\small
\caption{First-cohort forward KL (nat) under the refined numerical evaluation. All entries are numerically resolved. The same eight datasets and the same reference are used for each column within a row. Bold entries meet the posterior criterion, which uses a descriptive upper score rather than the point estimate alone.}
\label{tab:continuousAll}
\begin{tabular}{@{}rrrrrrrr@{}}
\toprule
Data & Joint & Direct & Aligned & +mass & Fixed (3,2) & Fixed (6,3) & Adaptive \\
\midrule
1 & 0.23647 & 0.09415 & 0.01453 & \textbf{0.00109} & 0.00694 & \textbf{0.00082} & \textbf{0.00109} \\
2 & 4.14267 & 4.02118 & 0.08969 & 0.01444 & \textbf{0.00040} & \textbf{0.00040} & \textbf{0.00040} \\
3 & 0.74438 & 0.36733 & 0.45449 & 0.45137 & 0.22041 & 0.19893 & 0.19914 \\
4 & 1.36456 & 1.30397 & 0.38320 & 0.07535 & \textbf{0.00134} & \textbf{0.00130} & \textbf{0.00134} \\
5 & 0.03768 & 0.03481 & \textbf{0.00050} & \textbf{0.00047} & \textbf{0.00047} & \textbf{0.00008} & \textbf{0.00047} \\
6 & 0.68963 & 0.61974 & 0.91923 & 0.91862 & 0.01908 & 0.00819 & 0.00847 \\
7 & 2.90581 & 2.39697 & 0.20005 & 0.09093 & \textbf{0.00007} & \textbf{0.00005} & \textbf{0.00007} \\
8 & 0.00925 & \textbf{0.00225} & \textbf{0.00174} & \textbf{0.00173} & \textbf{0.00462} & \textbf{0.00074} & \textbf{0.00172} \\
\bottomrule
\end{tabular}

\end{table}

Table~\ref{tab:continuousAll} shows why it matters to retain the individual comparisons. Alignment substantially helps several targets but increases KL on datasets 3 and 6. Mass refinement and shape refinement address different discrepancies. The largest two errors persist even after both interventions. With the refined hierarchy, the fixed high-cap fit and adaptive fit have no resolved KL difference on seven datasets; the high-cap fit is better on dataset 8. The fixed low-cap fit is worse than the adaptive fit on four datasets and is never resolved as better. These contrasts use common importance draws and descriptive numerical intervals. The numerical replicates assess integration precision, not variation across datasets.

\paragraph{Where the sections go.}
A retrospective control isolates the placement of the added sections. It keeps ATL's initial law, component limits, mass construction and inner fits. It adds the same number of sections, but spaces them evenly in $w$ between the $0.0005$ and $0.9995$ quantiles of the initial marginal instead of placing them where the diagnostics point. On the first cohort this evenly spaced variant passed both criteria on three datasets, against six for ATL, and passed prediction on six, against seven (Table~\ref{tab:alllaplace}). Its median construction time was 54.7 minutes, against 46.9 for ATL. Raising the fixed limits from $(3,2)$ to $(6,3)$ on the adaptive grid changed the joint count from five to six (Table~\ref{tab:continuous}), so on this cohort the placement of sections mattered more than their component limits.

\clearpage
\section{Prospective evaluation on independent neural regression datasets}
\label{app:confirm}

\paragraph{Design.}
The second cohort uses eight previously unseen datasets with four observations and $\alpha=32768$. The first four datasets have noiseless responses and the remaining four have noise of standard deviation $0.06$. The design, fitting rules, comparison methods and thresholds were fixed before evaluation. Seeds were chosen without screening the posterior. We applied the first cohort's ATL constructor unchanged. All eight datasets enter the denominator, including construction failures. No dataset was replaced and no retrospective change to the reference or evaluation domain was needed. The fitted Laplace comparison in Appendix~\ref{app:laplace} covers only the first cohort.

\paragraph{Reference precision.}
Each reference uses two independently adapted proposals with $2^{22}$ final draws each. Both batches must have an effective sample size of at least 250,000, a relative standard error of the evidence at most $0.002$ and a largest normalized weight at most $0.001$. Two log likelihood calculations must agree within $10^{-5}$ on the check points. The replicate log evidences must agree within four combined standard errors, with the tolerance clipped to $[0.001,0.01]$. The checks also cover moments and distribution functions. All eight references meet these criteria, including the case without an ATL fit. KL uses the same domain and numerical tolerances as the refined first cohort.

\begin{table}[h]
\centering
\caption{Second cohort. Forward KL is in nat. $W$ is the largest group mean standardized predictive distance. GMM uses 128 global components. The replacement uses the ATL marginal and up to 16 components per bivariate section. A dash marks an unavailable fit. The starred KL estimate is numerically inconclusive.}
\label{tab:replication}
\begin{tabular}{lrrrrr}
\toprule
Dataset & ATL KL & GMM KL & ATL $W$ & GMM $W$ & Replacement KL \\
\midrule
24101 & 0.000453 & 0.000891 & 0.002794 & 0.003888 & 0.015482 \\
24102 & --- & 0.001154 & --- & 0.002455 & --- \\
24103 & 0.000864 & 0.001172 & 0.005992 & 0.006860 & 0.029113 \\
24104 & 0.000404 & 0.000777 & 0.002460 & 0.003930 & 0.017264 \\
24105 & 0.000317 & 0.001089 & 0.003927 & 0.006889 & 0.017381$^*$ \\
24106 & 0.002290 & 0.007543 & 0.001353 & 0.002478 & 0.013967 \\
24107 & 0.000561 & 0.000876 & 0.003346 & 0.002780 & 0.035914 \\
24108 & 0.001190 & 0.000813 & 0.005564 & 0.002860 & 0.017777 \\
\bottomrule
\end{tabular}
\end{table}

\paragraph{Numerical checks.}
Across the 16 reference batches, the minimum effective sample size exceeded 3.21 million, the largest relative standard error was below $0.00027$, and no normalized weight exceeded $7.3\times10^{-6}$. The largest absolute difference between the two likelihood calculations was below $5.2\times10^{-7}$. These checks measure numerical agreement and can miss modes absent from both proposals.

\paragraph{Predictive agreement and posterior error.}
Table~\ref{tab:replication} lists the forward KL and predictive distance of each fit. Each fit supplies two independent batches of $2^{17}$ predictive draws. On dataset 24106 the GMM gives a worst-group mean distance of $0.00248$, well inside the $0.03$ limit, but its KL of $0.00754$ nat exceeds the $0.005$ tolerance. The same distinction appears more often when we keep the ATL marginal and change the conditional fits. With four or sixteen components, all seven available replacements pass prediction, six fail posterior KL and one is inconclusive. The replacement changes both the family and the fitting locations (33 quantiles instead of the adaptive grid). The fixed-cap $(6,3)$ hierarchy, which shares the adaptive grid, passes both checks on the same seven datasets as ATL.

\paragraph{Which local choices matter?}
For the local estimators of Appendix~\ref{app:localfits}, the paired comparisons in this cohort separate grid resolution from mixture capacity. At a cap of eight, the estimator based on shared samples has lower KL on all eight datasets with 33 nodes than with 17. Using $w$ as the axis instead of $u$ helps on six datasets and hurts on two. Against $v$, one comparison favors $w$ and seven are inconclusive. Raising the cap from four to sixteen favors the larger mixture in only one resolved comparison for each local estimator. None of the seven available differences from replacing the longitudinal mass alone is resolved. The data give stronger evidence for finer spacing in this range than for a larger cap.

\clearpage
\subsection{Why a small global truncation error can halt a local fit}
For seed 24102 at $w=6.875$, the log integral over $|u|,|v|\leq R$ rises from $-693.85$ at $R=9$ to $-88.68$ at $R=12$. The dominant peak lies near $v=9.38$. Too few quadrature nodes have appreciable weight for mixture initialization. Refinement resolves the integral inside the smaller box but still excludes the peak. To assess the global effect, we bound the probability outside the entire box.

The following retrospective calculation uses the exact posterior before sign folding. Write $h=(w,u,v)$, $s=\tanh(Xh)$, $F=[\mathbf 1,s]$, $H=I+\alpha F^\top F$ and $\beta=(b,a)$. Omitting the common observation constant, integration over the linear parameters gives
\[
 Q_h(\beta)=\alpha\|y-F\beta\|^2+\|\beta\|^2,\qquad
 L(h)=\frac{\exp[-\min_\beta Q_h(\beta)/2]}{\sqrt{\det H}}.
\]

\paragraph{Upper bound on the likelihood.}
Subscript $c$ denotes centering. Put $A=1+4\alpha$, $D=1+\alpha\|s_c\|^2$, and $C=\alpha\|y_c\|^2$. Expanding the determinant gives $\det H=AD+4\alpha\bar s^2$. Dropping the intercept penalty and minimizing over the slope yields
\[
 \min_\beta Q_h(\beta)\ \geq\
 \min_a\{\alpha\|y_c-a s_c\|^2+a^2\}
 = C-\frac{\alpha^2(s_c^\top y_c)^2}{D}\ \geq\ \frac{C}{D},
\]
where the last inequality is Cauchy--Schwarz. The expression on the right below attains its maximum over $D>0$ at $D=C$,
\[
 L(h)\leq \frac{\exp[-C/(2D)]}{\sqrt{AD}}
 \leq \frac{\exp(-1/2)}{\sqrt{AC}} < 8.708\times10^{-6}.
\]

\paragraph{Lower bound on the normalizing integral.}
It suffices to find a small region whose contribution to $Z$ is known to exceed a positive number. We use cubes of half-width $d=0.0005$ with centers
\[
 h_j=(0.058,-0.815,0.424)+2d\,j,\qquad j\in\{-32,\ldots,32\}^3 .
\]
These centers use the generating parameters solely for this retrospective calculation. The cubes have disjoint interiors and lie in $w>0$. Their reflections contribute the same amount. For each center let $\beta_j=(b_j,a_j)$ minimize $Q_{h_j}$ and let $r_j=y-F(h_j)\beta_j$. The activation in row $i$ varies by at most $\delta_i=d\|X_i\|_1$ across the cube relative to its center. Evaluating at the fixed $\beta_j$ gives
\[
 \min_\beta Q_h(\beta)\leq U_j=\alpha\sum_i (|r_{ji}|+|a_j|\delta_i)^2+\|\beta_j\|^2,\qquad
 \det H\leq V_j=A\left[1+\alpha\sum_i(|s_i(h_j)|+\delta_i)^2\right].
\]
Using the smallest standard Gaussian prior density in each cube gives
\[
 Z\geq \frac{2(2d)^3}{(2\pi)^{3/2}}\sum_j
 \frac{\exp\{-[U_j+\sum_k(|h_{jk}|+d)^2]/2\}}{\sqrt{V_j}}
 >1.825\times10^{-13}.
\]

\paragraph{Omitted probability.}
A union bound under the prior now gives
\[
 \Pr\bigl(|u|>9\ \text{or}\ |v|>9\ \text{or}\ |w|>10\mid y\bigr)
 \leq [4\Phi(-9)+2\Phi(-10)]\,\frac{8.708\times10^{-6}}{1.825\times10^{-13}} < 2.16\times10^{-11}.
\]
The numerical evaluations use ordinary floating point. The bound concerns omitted posterior mass. It cannot bound the interpolation error or the KL of a hypothetical completed fit. The construction remains unavailable.

\clearpage
\section{Accuracy and cost of global and conditional mixtures}
\label{app:global}

\subsection{What the comparison measures}
A global mixture fits one density for $(w,u,v)$. The hierarchy fits the density of $w$, then $u$ given $w$, then $v$ given $(w,u)$. Both laws admit a conditional factorization. The difference lies in which functions share parameters and where the fit spends its density evaluations (Section~\ref{sec:globalmix}). The comparison between ATL and the global mixture measures the combined effect of these choices. Only the global and local fits to the same weighted sample share a target evaluation budget.

\paragraph{Global fit.}
We fit $K=32,64,128,256$ components by weighted EM on $2^{18}$ independent draws from an adapted Student-$t$ mixture. Adaptation and fitting use data separate from evaluation. The proposal uses a pilot of $2^{16}$ draws and four adaptation batches of $2^{17}$ each. Adaptation changes the sampling density, while the importance weights retain the same target \citep{cappe2008}. Each fit uses three starts, at most 200 iterations and a covariance eigenvalue floor of $10^{-10}$. The lowest training cross-entropy selects the start. Folding accounts for sign symmetry. A standard normal prior component of weight $10^{-6}$ gives both methods full support, as in defensive mixtures \citep{hesterberg1995}.

The comparison of capacities is retrospective in the first cohort. The 128-component mixture passed on all eight datasets and was specified in advance for the second cohort. The second cohort also compares it with a 16-component conditional mixture fitted to the same weighted sample. Both use the same target evaluations, including an independent validation sample of $2^{17}$. None of the eight local fits meets the joint criterion, compared with seven global fits. This comparison concerns a particular local estimator. It does not imply that a global mixture is inherently more expressive.

\begin{table}[h]
\centering\small
\caption{Accuracy and construction cost on all planned datasets. $J$ counts joint passes, $P$ predictive passes and $U$ unavailable or inconclusive joint decisions, each out of eight. $D$ is median forward KL in $10^{-3}$ nat, including inconclusive estimates when available. $N$ counts millions of target evaluations and $T$ is elapsed time in minutes, both medians over constructed fits. The rows below the line are ATL with fixed limits and the local estimators of Appendix~\ref{app:localfits}.}
\label{tab:costs}
\setlength{\tabcolsep}{4pt}
\begin{tabular}{@{}lrrrrrrrrrrrr@{}}
\toprule
&\multicolumn{6}{c}{First cohort}&\multicolumn{6}{c}{Second cohort}\\
\cmidrule(lr){2-7}\cmidrule(l){8-13}
Method & $J$ & $P$ & $U$ & $D$ & $N$ & $T$ & $J$ & $P$ & $U$ & $D$ & $N$ & $T$\\
\midrule
ATL & 6 & 7 & 0 & 1.22 & 1073.968 & 46.9 & 7 & 7 & 1 & 0.56 & 863.704 & 32.8 \\
GMM-32 & 5 & 8 & 0 & 3.83 & 0.867 & 6.1 & 7 & 8 & 0 & 1.87 & 0.998 & 2.2 \\
GMM-64 & 7 & 8 & 0 & 1.98 & 0.867 & 10.6 & 7 & 8 & 0 & 1.05 & 0.998 & 2.4 \\
GMM-128 & 8 & 8 & 0 & 1.59 & 0.867 & 21.6 & 7 & 8 & 0 & 0.99 & 0.998 & 2.7 \\
GMM-256 & 6 & 8 & 0 & 1.64 & 0.867 & 41.7 & 7 & 8 & 0 & 1.19 & 0.998 & 3.4 \\
\midrule
High caps $(6,3)$ & 6 & 7 & 0 & 0.79 & 1073.968 & 46.9 & 7 & 7 & 1 & 0.55 & 863.704 & 32.8 \\
Bank 4 & 0 & 7 & 1 & 35.80 & 0.998 & 3.9 & 0 & 8 & 0 & 23.58 & 0.998 & 3.1 \\
Bank 8 & 0 & 7 & 1 & 36.12 & 0.998 & 4.5 & 0 & 8 & 0 & 17.92 & 0.998 & 2.6 \\
Bank 16 & 0 & 7 & 1 & 36.40 & 0.998 & 5.7 & 0 & 8 & 0 & 18.01 & 0.998 & 2.7 \\
Bank 8, coarse & 0 & 6 & 0 & 65.61 & 0.998 & 3.3 & 0 & 8 & 0 & 23.28 & 0.998 & 2.3 \\
Bank 8, axis $u$ & 0 & 6 & 0 & 57.56 & 0.998 & 4.7 & 0 & 6 & 0 & 86.38 & 0.998 & 2.5 \\
Bank 8, axis $v$ & 0 & 7 & 1 & 40.14 & 0.998 & 4.5 & 0 & 8 & 0 & 17.09 & 0.998 & 2.6 \\
Section 4 & 0 & 7 & 1 & 34.57 & 1.268 & 3.8 & 0 & 8 & 1 & 21.87 & 1.268 & 3.7 \\
Section 16 & 0 & 7 & 1 & 35.97 & 1.268 & 4.7 & 0 & 8 & 1 & 18.12 & 1.268 & 3.3 \\
Section 4 + ATL mass & 0 & 7 & 1 & 34.02 & 1075.235 & 50.8 & 0 & 7 & 2 & 16.70 & 864.972 & 36.5 \\
Section 16 + ATL mass & 0 & 7 & 1 & 35.42 & 1075.235 & 51.9 & 0 & 7 & 2 & 17.38 & 864.972 & 36.1 \\
\bottomrule
\end{tabular}
\end{table}

\paragraph{Cost accounting.}
Table~\ref{tab:costs} charges each global fit for its full proposal and training sample. ATL includes the shared construction and its error diagnostics. The replacement fits with ATL mass include the entire cost of ATL because the cost of acquiring its mass alone was unavailable. The first five rows use the fitted laws from the respective cohort comparisons. The lower rows use a separate diagnostic comparison on the same first eight datasets and the prospective comparison on the second eight. The first global fits used CPU EM. The second used GPU acceleration for large EM calculations, while the ATL hierarchy ran on CPU. Density counts exclude the arithmetic of EM. Neither timing nor density counts alone measure algorithmic efficiency independently of implementation.

\clearpage
\subsection{Paired differences in posterior accuracy}
\label{app:paired}
We estimate both KL values in a pair on common draws. If $D_{jr}$ and $s_{jr}$ are the estimate and its standard error for method $j$ in replicate $r$, define $a_j=\max(0.0002,0.02\max_r|D_{jr}|,3\max_r s_{jr})$. For each pair the interval spans the two replicate differences and extends by $a_1+a_2$ on each side. We report a direction only when both estimates meet the numerical checks and the interval excludes zero. The intervals describe numerical precision on one dataset. They are neither simultaneous confidence intervals nor estimates of variation across datasets.

\begin{table}[h]
\centering\small
\caption{Forward KL of ATL minus that of GMM-128, in $10^{-3}$ nat. Each estimate averages the two paired differences. The same fitted law may have slightly different numerical integrals in different comparison groups. We use the common group for each pair and count each dataset once.}
\label{tab:globalpairs}
\begin{tabular}{@{}lrrrl@{}}
\toprule
Dataset & Difference & Lower & Upper & Lower KL\\
\midrule
24001 & $-2.185$ & $-3.008$ & $-1.363$ & ATL \\
24002 & $-0.521$ & $-0.948$ & $-0.095$ & ATL \\
24003 & $200.035$ & $190.542$ & $209.527$ & GMM \\
24004 & $0.243$ & $-0.164$ & $0.651$ & Unresolved \\
24005 & $-0.623$ & $-1.038$ & $-0.208$ & ATL \\
24006 & $4.574$ & $3.239$ & $5.910$ & GMM \\
24007 & $-1.999$ & $-2.640$ & $-1.358$ & ATL \\
24008 & $-0.966$ & $-1.899$ & $-0.032$ & ATL \\
\midrule
24101 & $-0.438$ & $-0.845$ & $-0.031$ & ATL \\
24102 & --- & --- & --- & Unavailable \\
24103 & $-0.309$ & $-0.739$ & $0.122$ & Unresolved \\
24104 & $-0.373$ & $-0.774$ & $0.028$ & Unresolved \\
24105 & $-0.772$ & $-1.173$ & $-0.371$ & ATL \\
24106 & $-5.253$ & $-7.114$ & $-3.393$ & ATL \\
24107 & $-0.315$ & $-0.719$ & $0.088$ & Unresolved \\
24108 & $0.377$ & $-0.040$ & $0.794$ & Unresolved \\
\bottomrule
\end{tabular}
\end{table}

The largest difference favoring the global mixture was $0.20$ nat, on a first-cohort dataset. The two differences favoring the global mixture occur where ATL misses the posterior criterion. One difference favoring ATL occurs where the global fit misses it. Restricting attention to fits that pass both tests would exclude precisely these three comparisons. Table~\ref{tab:globalpairs} retains all planned datasets.

\subsection{How the conditional fits use their samples}
\label{app:localfits}
The local fits in Table~\ref{tab:costs} use 33 quantiles from 0.001 to 0.999. The coarse grid uses every other quantile. The number in each row denotes the maximum number of bivariate components. The default axis is $w$. The alternative axes permute the coordinates and fold the sign accordingly.

\paragraph{Shared sample (Bank).}
At each quantile, a kernel assigns more weight to nearby draws. A local linear regression adjusts their transverse coordinates to the central section. The window expands if the effective sample size falls below 512. This reuses all target evaluations but can smooth over sharp changes in conditional shape.

\paragraph{Conditional sample (Section).}
Each location instead receives $2^{13}$ fresh importance samples from a conditional proposal. In both local estimators, weighted EM fits whitened coordinates. Between nodes we interpolate means and Cholesky factors and mix the standardized endpoint densities. A monotone cubic interpolation of the weighted longitudinal distribution gives the default marginal. The last two rows use ATL's log-linear marginal and apply the prior component only once. The different grids preclude attributing the entire error to conditional factorization.
\clearpage

\paragraph{Conditioning a global mixture.}
For a joint Gaussian mixture with fixed weights $a_j$, joint means $(m_{s,j},m_{z,j})$ and block covariances $C_j$, conditioning on scalar $s$ gives weights proportional to $a_j\Normal(s;m_{s,j},C_{ss,j})$ and component parameters
\begin{align*}
 m_{z\mid s,j}&=m_{z,j}+C_{zs,j}C_{ss,j}^{-1}(s-m_{s,j}),\\
 C_{z\mid s,j}&=C_{zz,j}-C_{zs,j}C_{ss,j}^{-1}C_{sz,j}.
\end{align*}
Each component has an affine conditional mean and a fixed covariance. The mixture mean can curve as the weights change. ATL lets even one component follow a curved path and vary in width. Section~\ref{sec:oracle} shows that this alone was not enough, and Section~\ref{sec:globalcost} uses the global mixture as a control.

\clearpage
\subsection{Sectional and global laws on the test targets}
\label{app:twobytwo}
Section~\ref{sec:globalcost} uses the global mixture as a control. To fill the other cells of that comparison with test data rather than development targets, we evaluated a Gaussian and a mixture, each built by sections or as one global density, on both networks (Table~\ref{tab:twobytwo}). The laws, the primary mixture size $K=128$ and the analysis were fixed before these evaluations. The targets, references and criteria are those of Sections~\ref{sec:construction_results} and~\ref{sec:globalcost}, so these results are not an independent confirmation.

\paragraph{Laws.}
On the first network the sectional laws reuse the stored fits behind Table~\ref{tab:main}. One Gaussian per section is the single-component fit on the same grid, which the constructor chose while fitting up to three components. The global mixtures follow the recipe of this appendix in two dimensions, with $K$ from 4 to 256 and the proposal's grid in $w$ extended to 13. The global Gaussian matches the moments of the same weighted draws. The collapsed Laplace approximation is centered at the best of 26 optimizations of the collapsed log density and uses the Hessian there, with eigenvalues clipped to $[0.15,10^8]$. Each global law is charged for its full proposal and samples. Two further Gaussians follow common practice: the Laplace approximation of all four parameters at the joint mode, with the generalized Gauss--Newton precision of linearized Laplace \citep{daxberger2021} or the exact Hessian. As for every other law, we keep their $(w,u)$ marginal and replace their law of $(b,a)$ given $(w,u)$ by the exact one, Eq.~\eqref{eq:restore}. By the chain rule, Eq.~\eqref{eq:chain} with $(w,u)$ in place of $s$, this can only lower their forward KL, so it favors these two Gaussians. We fixed how to read their results before running them. On the second network the sectional Gaussian replaces ATL's law within each section by one bivariate Gaussian with ATL's moments and keeps ATL's marginal. The Gaussian hierarchy replaces each scalar mixture in ATL by a Gaussian with the same mean and variance, so the mean of $v$ still moves with $u$.

\begin{table}[h]
\centering\small
\caption{Joint passes of Gaussian and mixture laws built by sections or as one global density. The first network uses the 24 targets of Table~\ref{tab:main}; the second uses the 15 datasets with an ATL fit. $D$ is the median of the quantity compared with the $0.005$-nat tolerance, in $10^{-3}$ nat: the decision score for the first network and forward KL for the second. $^\dagger$First cohort only: no fitted Gaussian met the predictive criterion (Section~\ref{sec:laplacecomparison}); $D$ is for the moment-matched Gaussian (Appendix~\ref{app:sensitivity}).}
\label{tab:twobytwo}
\setlength{\tabcolsep}{3.2pt}
\begin{tabular}{@{}llrrrrrrrr@{}}
\toprule
&&\multicolumn{4}{c}{First network}&\multicolumn{4}{c}{Second network}\\
\cmidrule(lr){3-6}\cmidrule(l){7-10}
Law & Built & $\alpha{=}512$ & $32{,}768$ & All & $D$ & First & Second & All & $D$\\
\midrule
Gaussian & sections & 2/12 & 7/12 & 9/24 & 14.5 & 1/8 & 2/7 & 3/15 & 17.5\\
Gaussian hierarchy & sections & --- & --- & --- & --- & 2/8 & 3/7 & 5/15 & 9.19\\
Mixture (ATL) & sections & 12/12 & 12/12 & 24/24 & 0.47 & 6/8 & 7/7 & 13/15 & 0.86\\
Gaussian & global & 0/12 & 0/12 & 0/24 & 381 & 0/8$^\dagger$ & --- & --- & 2340$^\dagger$\\
Laplace & global & 0/12 & 0/12 & 0/24 & 3191 & --- & --- & --- & ---\\
Laplace, GGN, 4D & global & 0/12 & 0/12 & 0/24 & 1062 & --- & --- & --- & ---\\
Laplace, Hessian, 4D & global & 0/12 & 0/12 & 0/24 & 938 & --- & --- & --- & ---\\
Mixture (GMM-128) & global & 12/12 & 12/12 & 24/24 & 0.46 & 8/8 & 6/7 & 14/15 & 1.10\\
\bottomrule
\end{tabular}
\end{table}

\paragraph{Family and construction.}
In both networks the mixtures passed and the Gaussians mostly failed, whether built by sections or globally. Sections helped the Gaussian on the first network, from no passes to nine of 24, and most of that gain came at the higher precision. At $\alpha=32{,}768$ one Gaussian per section passed on seven of 12 targets, with median score $0.0036$ nat, against $0.042$ nat at $\alpha=512$. The global Gaussian moved the other way: its median score rose from $0.27$ nat at $\alpha=512$ to $0.95$ at $\alpha=32{,}768$. One reading is that a global Gaussian follows a curved ridge less well as the posterior narrows, and that letting the center and width vary across sections reduces this error. Sections also change the covariance and the marginal, so the comparison does not isolate the curvature. The second network was evaluated only at $\alpha=32{,}768$, and there one Gaussian per section passed on three of 15 datasets. Letting the mean of $v$ move with $u$ raised the count to five. The two four-parameter Laplace approximations passed on no first-network target, even with the exact law of $(b,a)$. Their KL was resolved on all 24 targets, and their box KL stayed above $0.19$ nat, 38 times the tolerance. The GGN version had median scores of $0.49$ nat at $\alpha=512$ and $3.16$ at $\alpha=32{,}768$. Its linearized predictive failed the predictive check on 22 targets and was inconclusive on two.

\paragraph{Mass along the ridge.}
Equation~\eqref{eq:chain} splits each score into a longitudinal term, the error in the marginal of $w$, and a transverse term, the error within sections. Both are computed for the evaluated law, after sign folding and with the defensive component, and they add up to its KL on the evaluation box. The transverse term is nonnegative, so a law that keeps a given marginal of $w$ has at least that marginal's longitudinal term as its KL, whatever it does within sections. Table~\ref{tab:longitudinal} gives this term for the four Gaussian marginals of $w$ on the 24 first-network targets. None came within the tolerance on any target. The smallest value was $0.066$ nat, for the GGN Laplace, 13 times the tolerance. Keeping Laplace's marginal of $w$ and refitting the sections, with any conditional family, therefore could not have passed on these targets. ATL's marginal contributed a median of $1.2\times10^{-6}$ nat and at most $1.9\times10^{-5}$. With that marginal, one Gaussian per section passed on nine of the 24 targets and up to three components on all 24 (Table~\ref{tab:twobytwo}). On these targets neither the marginal nor the sections alone could be left Gaussian.

As precision rose, the median longitudinal term grew for all four marginals, but the transverse term grew faster. For the collapsed Laplace approximation, the longitudinal share of the box KL fell from a median of $0.80$ at $\alpha=512$ to $0.43$ at $\alpha=32{,}768$, and the transverse term was the larger one on eight of 12 targets at the higher precision and on none at the lower.

\begin{table}[h]
\centering\small
\caption{Longitudinal term of Eq.~\eqref{eq:chain} for the Gaussian marginals of $w$ on the 24 first-network targets, in nat. Medians at each precision, the minimum over all 24 targets, and the median share of the box KL that the term accounts for. The tolerance is $0.005$.}
\label{tab:longitudinal}
\begin{tabular}{@{}lrrrrr@{}}
\toprule
&\multicolumn{2}{c}{Median}&&\multicolumn{2}{c}{Share}\\
\cmidrule(lr){2-3}\cmidrule(l){5-6}
Marginal of $w$ & $\alpha{=}512$ & $32{,}768$ & Min & $\alpha{=}512$ & $32{,}768$\\
\midrule
Laplace, collapsed & 1.65 & 1.90 & 0.216 & 0.80 & 0.43\\
Gaussian, global & 0.139 & 0.322 & 0.089 & 0.61 & 0.37\\
Laplace, GGN, 4D & 0.167 & 0.368 & 0.066 & 0.36 & 0.13\\
Laplace, Hessian, 4D & 0.182 & 0.365 & 0.089 & 0.44 & 0.13\\
\bottomrule
\end{tabular}
\end{table}

\begin{table}[h]
\centering\small
\caption{Joint passes on the 24 first-network targets as the number of components grows. Parameters count stored numbers: $6K-1$ for a folded global mixture, and three per stored component and section for the 105 sections of the sectional laws. $P$ counts predictive passes, $M$ laws that passed prediction but missed the posterior criterion, and $D$ is as in Table~\ref{tab:twobytwo}.}
\label{tab:kcurve}
\begin{tabular}{@{}lrrrrrrr@{}}
\toprule
Law & Parameters & $\alpha{=}512$ & $32{,}768$ & All & $P$ & $M$ & $D$\\
\midrule
Sections, $K=1$ & 315 & 2 & 7 & 9 & 14 & 5 & 14.5\\
Sections, $K\le2$ & 630 & 7 & 10 & 17 & 24 & 7 & 1.25\\
Sections, $K\le3$ & 945 & 12 & 12 & 24 & 24 & 0 & 0.47\\
\midrule
Global, $K=4$ & 23 & 1 & 0 & 1 & 15 & 14 & 27.0\\
Global, $K=8$ & 47 & 3 & 9 & 12 & 24 & 12 & 4.96\\
Global, $K=16$ & 95 & 11 & 12 & 23 & 24 & 1 & 1.19\\
Global, $K=32$ & 191 & 12 & 12 & 24 & 24 & 0 & 0.58\\
Global, $K=64$ & 383 & 12 & 12 & 24 & 24 & 0 & 0.50\\
Global, $K=128$ & 767 & 12 & 12 & 24 & 24 & 0 & 0.46\\
Global, $K=256$ & 1535 & 12 & 12 & 24 & 24 & 0 & 0.48\\
\bottomrule
\end{tabular}
\end{table}

\paragraph{Number of components.}
The global mixture passed on 23 of 24 targets with 16 components and on all of them with 32 or more (Table~\ref{tab:kcurve}). With 32 components it stores 191 numbers, against 945 for the three-component sectional law. Every fit with eight or more components, and most fits with four, stopped at the limit of 200 EM iterations. So did every second-cohort fit of the second network in Table~\ref{tab:costs}; the first-cohort fits did not record why EM stopped. The counts therefore describe this fitting recipe, not converged maximum-likelihood fits; some failures with few components may come from optimization.

\paragraph{What prediction missed.}
In 39 cases a law passed every predictive check while missing the posterior criterion (column $M$). All 39 scored between $0.0051$ and $0.039$ nat. Every law that failed a predictive check scored at least $0.022$ nat, no law above $0.039$ nat passed prediction, and neither the global Gaussian nor Laplace passed it on any target. Prediction caught the large errors but not those up to about eight times the tolerance. An eight-component global mixture passed all 24 predictive checks and the posterior criterion on 12.

\paragraph{Cost.}
On the first network ATL needed between 209,335 and 228,056 target evaluations per target (Appendix~\ref{app:fit}), and each global law was charged a median of 990,148, more than four times as many. ATL and the global mixtures with 32 or more components passed on all 24 targets. On the second network, where each section is two-dimensional, ATL used roughly a thousand times as many evaluations as the global mixtures (Table~\ref{tab:costs}). So in these two networks sections saved target evaluations when they were one-dimensional and cost far more when they were two-dimensional.

\section{Comparison with conventional and fitted Laplace approximations}
\label{app:laplace}

\subsection{Common posterior and Gaussian fitting}
The fitted Gaussian comparison is retrospective. All methods use the same eight datasets, prior and likelihood as in Appendix~\ref{app:continuous}. The full-space approximations use $\theta=(b,a,w,u,v)$, whereas the collapsed approximations use $h=(w,u,v)$ and sample $(b,a)$ from their exact Gaussian conditional. For both spaces the sign symmetry is applied when comparing parameter distributions, and prediction uses the full nonlinear network. Thus the 3D methods have the same benefit of analytic marginalization as ATL.

We use the Euclidean MAP and a regularized full Hessian for ordinary Laplace, with curvature eigenvalues clipped to $[0.15,10^8]$. RLA-F in the full space uses the original Fisher metric $G=I+\alpha J^\top J$, with $J$ the Jacobian of the network at the observations. The base is the Euclidean MAP or the mode with respect to the Fisher volume, obtained by minimizing $-\log \pi(\theta)+\frac12\log\det G(\theta)$. Both use multistart optimization: 26 starts for the full Euclidean MAP and 27 for its Hausdorff counterpart. The collapsed Euclidean MAP uses 20 new starts and six from the initial importance sample; the collapsed Hausdorff search uses it and 25 normal starts.

The collapsed Fisher control is adapted to the marginal likelihood, not obtained by restricting the full-space metric. Write $t(h)=\tanh(Xh)$, where $X$ is the augmented design matrix and its columns correspond to $(w,u,v)$. Integrating the two independent standard normal linear parameters gives
\begin{equation}
 y\mid h\sim\Normal(0,C(h)),\qquad
 C(h)=\alpha^{-1}I+\mathbf 1\mathbf 1^\top+t(h)t(h)^\top .
\end{equation}
With $C_i=\partial C/\partial h_i$, we use
\begin{equation}
 G_{ij}(h)=\delta_{ij}+\tfrac12\operatorname{tr}(C^{-1}C_i C^{-1}C_j).
 \label{eq:collapsedFisher}
\end{equation}
The identity is the prior contribution. For directional derivatives $C_{\dot h}$ and $C_{\dot h\dot h}$, the contracted Christoffel symbols with a lowered index are
\begin{equation}
 \Gamma_i(\dot h,\dot h)=\tfrac12\operatorname{tr}
 \left[C^{-1}C_i C^{-1}\left(C_{\dot h\dot h}-C_{\dot h}C^{-1}C_{\dot h}\right)\right].
\end{equation}
The acceleration is $-G^{-1}\Gamma$. This provides a Fisher-metric comparison after marginalization; it is not a claim that Eq.~\eqref{eq:collapsedFisher} is the original full-space geometry.

For each base $\theta_0$ (or $h_0$), let $BB^\top=G(\theta_0)^{-1}$. Standard RLA-F draws $\epsilon\sim\Normal(0,I)$ and transports $B\epsilon$. The fitted law uses
\begin{equation}
 \theta=\operatorname{Exp}_{\theta_0}^{G}\!\left(B(m+L\epsilon)\right),
 \qquad \epsilon\sim\Normal(0,I).
 \label{eq:fittedRLA}
\end{equation}
The mean $m$ and full lower triangular factor $L$ are fitted, with positive diagonal entries parameterized exponentially. Matched affine controls replace the exponential in Eq.~\eqref{eq:fittedRLA} by $\theta_0+B(m+L\epsilon)$; the base, whitening, objective and search budget are identical, but both maps are fitted separately. The affine law is an ordinary Gaussian. We also fit ordinary Gaussians from five initializations in each space: ordinary Laplace, the two Fisher bases, and posterior-weighted moments in the quotient and signed coordinates. These five searches give the Euclidean family a broader search budget than any single Riemannian variant. We select the best Gaussian by the common fitting-validation score, not by its evaluated predictive error.

The fitting objective is the mean standardized sliced Wasserstein distance to a weighted posterior sample, computed from 128 quantiles on each of 24 fixed directions in the folded parameter space. Standardization uses the weighted standard deviation along each direction with a floor of $0.05$. For both families the training and validation samples each contain $2^{17}$ independent proposal draws, using a defensive Student-$t$ proposal adapted only to the target density. The reference evaluations are not used in fitting. The samples and seeds are identical in the two families. Effective sample sizes range from $76.5\%$ to $82.5\%$ of the respective samples, with maximum normalized importance weight $1.24\times10^{-4}$. We optimize $m$ and the strict lower triangle of $L$ in $[-4,4]$, and its log diagonal in $[-3,3]$, in the whitened coordinates. Two Powell searches allow 350 objective calls each using 256 common standard normals; a further 350 calls refine the best point with 512 independent normals. Selection uses 4096 independent normals, separate validation data and 24 additional fixed directions. The prescribed Gaussian is always among the candidates, so the fit keeps it whenever it beats the fitted candidates on validation. We do not fit the predictive test quantities or change hyperparameters of the posterior.

Geodesic integration uses adaptive fourth-order Runge--Kutta with step doubling and Richardson extrapolation, relative and absolute tolerances $2\times10^{-7}$ and $2\times10^{-9}$, and relative energy drift at most $0.002$. Failed paths invalidate a batch rather than being dropped. No failed paths were recorded in construction or evaluation. All 32 tangent fits select a nonstandard Gaussian on validation. Most searches terminate at the call limit; the comparisons are with the fitted laws obtained, not a certificate of the best possible Gaussian for an unrestricted base or covariance.

\subsection{Matched predictive comparisons}
\label{app:fittedpred}
The 32 predictive quantities and six groups are as in Appendix~\ref{app:multivariate}. For each dataset the evaluation starts with two independent replicates of 16,384 draws per method and uses 65,536 draws per replicate in a common refinement when an agreement check fails for a finite comparison. The affine and Gaussian controls are evaluated at both resolutions, and we compare all methods at the final RLA-F evaluation resolution of that dataset (five datasets at the larger budget). The ATL predictive results agree at the matched resolutions. A predictive pass requires all group mean standardized distances to be at most $0.03$ and all individual distances to be at most $0.08$, as well as numerical agreement. $W$ is the maximum of the group means across the four candidate/reference replicate pairs. A failed agreement check leaves the case inconclusive rather than converting it to a resolved predictive failure.

\begin{table}[ht]
\centering\small
\caption{Predictive comparison across all 21 configurations at matched counts. Medians include inconclusive point estimates; counts are out of eight.}
\label{tab:fittedall}
\begin{tabular}{@{}lrrrr@{}}
\toprule
Method & Pass & Fail & Inconclusive & Median $W$\\
\midrule
ATL & 7 & 1 & 0 & 0.0067\\
Laplace, 5D & 0 & 5 & 3 & 2.070\\
Laplace, 3D & 0 & 6 & 2 & 1.177\\
Fitted Gaussian, 5D & 0 & 3 & 5 & 1.682\\
Fitted Gaussian, 3D & 0 & 6 & 2 & 0.428\\
RLA-F, 5D E, standard & 0 & 8 & 0 & 0.515\\
Fisher affine, 5D E, standard & 0 & 2 & 6 & 4.291\\
RLA-F, 5D E, fitted & 0 & 8 & 0 & 0.256\\
Fisher affine, 5D E, fitted & 0 & 5 & 3 & 1.683\\
RLA-F, 5D H, standard & 0 & 8 & 0 & 0.303\\
Fisher affine, 5D H, standard & 0 & 3 & 5 & 4.149\\
RLA-F, 5D H, fitted & 0 & 8 & 0 & 0.204\\
Fisher affine, 5D H, fitted & 0 & 6 & 2 & 1.385\\
RLA-F, 3D E, standard & 0 & 7 & 1 & 0.519\\
Fisher affine, 3D E, standard & 0 & 3 & 5 & 1.439\\
RLA-F, 3D E, fitted & 0 & 8 & 0 & 0.127\\
Fisher affine, 3D E, fitted & 0 & 7 & 1 & 0.352\\
RLA-F, 3D H, standard & 0 & 7 & 1 & 0.515\\
Fisher affine, 3D H, standard & 0 & 2 & 6 & 2.075\\
RLA-F, 3D H, fitted & 0 & 8 & 0 & 0.123\\
Fisher affine, 3D H, fitted & 0 & 8 & 0 & 0.370\\
\bottomrule
\end{tabular}

\end{table}

\begin{table}[ht]
\centering\small
\caption{Individual worst-group mean standardized Wasserstein distances. E and H indicate the Euclidean and Hausdorff bases. Gaussian and RLA-F columns use the fitted laws. A question mark marks an inconclusive predictive decision.}
\label{tab:fittedcases}
\begin{tabular}{@{}rrrrrrrrr@{}}
\toprule
Data & Draws & ATL & Gauss. 5D & Gauss. 3D & RLA 5D E & RLA 5D H & RLA 3D E & RLA 3D H\\
\midrule
1 & 65,536 & 0.0061 & 1.701 & 0.422 & 0.104 & 0.0959 & 0.198 & 0.198\\
2 & 16,384 & 0.0070 & 2.015? & 0.551? & 0.254 & 0.234 & 0.0394 & 0.0362\\
3 & 65,536 & 0.114 & 1.663 & 0.435 & 0.347 & 0.288 & 0.182 & 0.182\\
4 & 65,536 & 0.0050 & 1.653? & 0.412 & 0.354 & 0.417 & 0.0969 & 0.0934\\
5 & 16,384 & 0.0105 & 1.249? & 0.375 & 0.139 & 0.0941 & 0.114 & 0.0942\\
6 & 65,536 & 0.0063 & 3.094? & 1.303? & 0.401 & 0.204 & 0.192 & 0.203\\
7 & 65,536 & 0.0031 & 2.644? & 1.264 & 0.201 & 0.203 & 0.0932 & 0.0915\\
8 & 16,384 & 0.0127 & 0.619 & 0.155 & 0.258 & 0.146 & 0.141 & 0.151\\
\bottomrule
\end{tabular}

\end{table}

Table~\ref{tab:fittedall} summarizes all 21 configurations, and Table~\ref{tab:fittedcases} gives the individual distances for ATL and the fitted laws. The 64 RLA-F predictions include 62 resolved failures and two inconclusive decisions (both prescribed collapsed laws). All RLA-F point estimates exceed those of ATL. In the comparison with the affine controls, all 64 point differences favor geodesic transport, including all 36 pairs in which both predictive decisions are resolved. All 64 ranges of the four matched replicate-pair differences lie below zero (Table~\ref{tab:fittedgeometry}); these are descriptive ranges, not confidence intervals. The fitted RLA-F laws also have lower point estimates than the best fitted Gaussian in the same space in 32 of 32 pairs; 31 ranges exclude zero and one overlaps it. This result supports the use of geodesics rather than attributing the full difference to the fit. Fitting improves RLA-F in 29 of 32 predictive comparisons, but the fitted geodesic laws still fail the absolute predictive tolerance on all eight targets. ATL's single predictive failure has $W=0.114$; the best fitted RLA-F value on that dataset is about $0.182$.

\begin{table}[ht]
\centering\small
\caption{Paired geometric comparison. $\Delta W=W_{\mathrm{RLA-F}}-W_{\mathrm{affine}}$. The last column counts datasets on which all four replicate-pair differences are negative, including numerically inconclusive decisions.}
\label{tab:fittedgeometry}
\begin{tabular}{@{}llrrrrr@{}}
\toprule
Base & Gaussian & RLA-F $W$ & Affine $W$ & Median $\Delta W$ & Both resolved & All pair differences $<0$\\
\midrule
5D E & standard & 0.515 & 4.291 & -3.732 & 2/8 & 8/8\\
5D E & fitted & 0.256 & 1.683 & -1.379 & 5/8 & 8/8\\
5D H & standard & 0.303 & 4.149 & -3.617 & 3/8 & 8/8\\
5D H & fitted & 0.204 & 1.385 & -1.126 & 6/8 & 8/8\\
3D E & standard & 0.519 & 1.439 & -0.969 & 3/8 & 8/8\\
3D E & fitted & 0.127 & 0.352 & -0.213 & 7/8 & 8/8\\
3D H & standard & 0.515 & 2.075 & -1.045 & 2/8 & 8/8\\
3D H & fitted & 0.123 & 0.370 & -0.277 & 8/8 & 8/8\\
\bottomrule
\end{tabular}

\end{table}

\subsection{Collapsed densities and computational cost}
The ordinary Gaussian and affine Fisher laws in the collapsed space have tractable normalized densities on the quotient: $q(h)+q(-h)$ for $w\geq0$, where $q$ is the signed Gaussian density. We evaluate forward KL using the posterior conditioned on the same box as Appendix~\ref{app:continuous}, with a fresh shared evaluation proposal and two independent replicates. The Gaussian laws here are pure. Appendix~\ref{app:sensitivity} quantifies the effect of adding the same prior weight as ATL. The six Gaussian controls and ATL have resolved KL on the same seven datasets; the remaining dataset is inconclusive for every density. All 42 resolved ATL-versus-Gaussian KL contrasts favor ATL. Six resolved ATL values meet the $0.005$-nat criterion; no Gaussian control meets it. The RLA-F distributions need not have an evaluated density, so this table does not assign KL to them or to approximations in the full space.

\begin{table}[ht]
\centering\small
\caption{Forward KL on the same seven resolved datasets. ATL includes a prior component of weight $10^{-6}$. The Gaussian rows omit it. See Table~\ref{tab:sensitivity} for matched prior weights.}
\label{tab:fittedkl}
\begin{tabular}{@{}lrrr@{}}
\toprule
Method & Resolved & KL passes & Median KL (nat)\\
\midrule
ATL & 7 & 6 & 0.00113\\
Laplace, 3D & 7 & 0 & 371.16\\
Fitted Gaussian, 3D & 7 & 0 & 4.33\\
Fisher affine, 3D E, standard & 7 & 0 & 283.33\\
Fisher affine, 3D E, fitted & 7 & 0 & 34.06\\
Fisher affine, 3D H, standard & 7 & 0 & 150.04\\
Fisher affine, 3D H, fitted & 7 & 0 & 161.74\\
\bottomrule
\end{tabular}

\end{table}

This is a comparison of fidelity, not a matched-cost benchmark. The fitted Riemannian controls require approximately $3.10\times10^9$ geodesic right-hand-side evaluations across their 32 fits; the affine controls require none. At the matched final sample counts, recorded median evaluation times for the four fitted RLA-F configurations range from 31.8--32.7 seconds (5D) and 222.6--245.2 seconds (3D) per two predictive replicates, compared with 2.48 seconds for ATL. These times exclude construction and have different draw counts across datasets. ATL requires the expensive density construction described in Appendix~\ref{app:continuous}. There is no claim of superiority at equal computational cost.
\clearpage

\subsection{Accuracy of prescribed Laplace approximations}
The prescribed approximations use the eight datasets of Appendix~\ref{app:continuous} and their revised references. Two independent evaluations of the same ATL density give overlapping KL intervals and identical joint decisions on all eight datasets. The full-space methods use the original five-parameter neural network; ATL and collapsed Laplace restore the linear parameters and the sign using the exact conditional described in Section~\ref{sec:model}. This is a comparison of the complete predictive laws under a common prior, observations and likelihood, not a one-factor intervention on the transport map. The full-space methods are Euclidean Laplace (ELA); a generalized Gauss--Newton (GGN) variant; last-layer and full linearized Laplace (LLLA and LLA); ELLA and VaLLA with sizes $m=2,4$; an affine Fisher control; two Fisher-metric Riemannian Laplace variants (RLA-F, with Euclidean and Hausdorff bases); and RLA-B. RLA-B uses the metric $I+\nabla U\nabla U^\top$ of \citet{bergamin2023} at the Euclidean mode. The ELLA and VaLLA implementations are small-model configurations of those approaches, not a study of their scaling behavior. The comparison does not assign weight-space KL to methods without an evaluated density.

The 32 scalar predictions and six groups are as in Appendix~\ref{app:multivariate}. We retain the group mean and maximum standardized $W_1$ tolerances of 0.03 and 0.08. For the full-space comparison, two predictive replicates of 16,384 draws per method are used, including an ATL control at the same count. The collapsed-density comparison uses 131,072 draws per replicate. Table~\ref{tab:alllaplace} reports resolved passes, resolved failures and inconclusive cases separately. A failed agreement check is not a resolved predictive failure, even if its point estimate is far above the prescribed tolerance. The medians are descriptive estimates over all eight datasets, including inconclusive results. Appendix~\ref{app:global} reports the global mixtures on these datasets.

\begin{table}[h]
\centering\small
\caption{All evaluated Laplace configurations. Median $W$ is the median over eight datasets of the largest group mean standardized Wasserstein distance. No cases are removed. The full-space methods and the matched ATL use the same predictive draw count.}
\label{tab:alllaplace}
\begin{tabular}{@{}lrrrrr@{}}
\toprule
Method & Draws per replicate & Pass & Fail & Inconclusive & Median $W$\\
\midrule
ATL & 131,072 & 7 & 1 & 0 & 0.0046\\
ATL (matched draws) & 16,384 & 6 & 0 & 2 & 0.0108\\
ATL, evenly spaced sections & 131,072 & 6 & 2 & 0 & 0.0064\\
Collapsed Laplace & 131,072 & 0 & 7 & 1 & 1.168\\
Full ELA & 16,384 & 0 & 1 & 7 & 2.104\\
Full GGN & 16,384 & 0 & 0 & 8 & 4.283\\
Last-layer LLA & 16,384 & 0 & 8 & 0 & 0.668\\
LLA & 16,384 & 0 & 4 & 4 & 0.896\\
ELLA ($m=2$) & 16,384 & 0 & 8 & 0 & 0.671\\
ELLA ($m=4$) & 16,384 & 0 & 8 & 0 & 0.641\\
VaLLA ($m=2$) & 16,384 & 0 & 0 & 8 & 7.529\\
VaLLA ($m=4$) & 16,384 & 0 & 4 & 4 & 0.896\\
Affine Fisher control & 16,384 & 0 & 2 & 6 & 4.194\\
RLA-F (Euclidean) & 16,384 & 0 & 7 & 1 & 0.507\\
RLA-F (Hausdorff) & 16,384 & 0 & 7 & 1 & 0.304\\
RLA-B (Euclidean) & 16,384 & 0 & 8 & 0 & 0.337\\
\bottomrule
\end{tabular}

\end{table}

\subsection{Paired comparisons and geodesic integration}
Table~\ref{tab:laplacecases} gives the individual estimates. The matched-count ATL has smaller estimated $W$ than every evaluated full-space Laplace configuration on every dataset; the numerical resolution is not sufficient to declare all these comparisons formally resolved. Here ordinary Laplace on the collapsed space includes a defensive prior of weight $10^{-6}$, unlike the pure Gaussian laws in Table~\ref{tab:fittedkl}. Its forward KL ranges from 4.92 to 16.88 nat, and all eight posterior decisions are resolved failures. The fresh ATL KL decisions agree with the earlier evaluation summarized in Table~\ref{tab:continuous}. The predictive failures of the Riemannian methods are not explained by failed geodesic integration: no failed paths are recorded for either RLA-F variant or RLA-B, and the maximum recorded energy drift is below $2.7\times10^{-5}$. Median right-hand-side evaluations per predictive replicate are approximately $2.28\times10^6$ and $2.32\times10^6$ for the two RLA-F configurations, and $1.23\times10^8$ for RLA-B.

\begin{table}[h]
\centering\small
\caption{Individual estimates of $W$. E and H denote the recorded Euclidean and Hausdorff configurations. A question mark indicates that the predictive decision is numerically inconclusive; it does not modify the displayed point estimate. The matched ATL and the three RLA columns use 16,384 draws per replicate; the other two columns use 131,072.}
\label{tab:laplacecases}
\begin{tabular}{@{}rrrrrrr@{}}
\toprule
Data & ATL & ATL matched & RLA-F (E) & RLA-F (H) & RLA-B (E) & Laplace\\
\midrule
1 & 0.0049 & 0.0137 & 0.450 & 0.180 & 0.354 & 1.461\\
2 & 0.0033 & 0.0106 & 0.381 & 0.323 & 0.321 & 0.999\\
3 & 0.111 & 0.123? & 1.156? & 1.132? & 0.623 & 6.088?\\
4 & 0.0049 & 0.0112? & 0.581 & 0.489 & 0.284 & 1.114\\
5 & 0.0055 & 0.0060 & 0.480 & 0.286 & 0.307 & 0.752\\
6 & 0.0044 & 0.0081 & 0.609 & 0.186 & 0.693 & 1.305\\
7 & 0.0034 & 0.0110 & 0.534 & 0.355 & 0.388 & 1.221\\
8 & 0.0022 & 0.0058 & 0.201 & 0.224 & 0.311 & 0.294\\
\bottomrule
\end{tabular}

\end{table}

The median construction time including fitting and prospective diagnostics is 46.9 minutes for ATL and below two seconds for the collapsed Laplace and the Riemannian baseline construction. The Riemannian methods incur a separate cost when generating predictions: the median recorded predictive evaluation times are 11.7 and 11.9 seconds for RLA-F, and 435 seconds for RLA-B, at the smaller draw budget. These timings are implementation-specific and include the recorded predictive evaluation work, not just draws. The adaptive density is sampled directly after construction. These comparisons establish neither a general complexity advantage nor a speed advantage for ATL. ATL with evenly spaced sections is described in Appendix~\ref{app:continuous}.

\clearpage
\section{Sensitivity of Gaussian approximations to the prior component}
\label{app:sensitivity}

A Gaussian may assign extremely low density to a small region that still has appreciable posterior probability. Forward KL is sensitive to that region through the term $-\log q$. A small prior component can therefore change KL substantially, even when a typical draw from the approximation looks the same.

We assess this effect retrospectively for the six collapsed Gaussian controls in Table~\ref{tab:fittedkl}. Let $q$ denote the folded density of a fitted or prescribed Gaussian and let $p_0$ be the folded standard normal prior on the three nonlinear parameters. We compare the same fit with and without the prior component,
\[
 q_\varepsilon=(1-\varepsilon)q+\varepsilon p_0,\qquad \varepsilon=10^{-6}.
\]
The change in forward KL for the box-conditioned target $\pi_B$ is
\[
 \KL(\pi_B\|q_\varepsilon)-\KL(\pi_B\|q)
 =-\mathbb E_{\pi_B}\log\!\left(1-\varepsilon+\varepsilon\,p_0/q\right).
\]
The ratio explains why the effect depends on the fit. A prior weight of one part per million can dominate the Gaussian density far from its center.

\begin{table}[h]
\centering
\caption{Median forward KL in nat on the seven datasets with resolved Gaussian KL in Table~\ref{tab:fittedkl}. The last two columns use the same new draws within each pair. E and H denote Euclidean and Hausdorff bases. ATL already has the prior component and its median in the original comparison is $0.00113$ nat.}
\label{tab:sensitivity}
\begin{tabular}{@{}lrrr@{}}
\toprule
 & Original estimate & \multicolumn{2}{c}{Paired sensitivity analysis}\\
\cmidrule(l){3-4}
Gaussian control & Pure & Pure & With prior\\
\midrule
Laplace & 371.16 & 374.42 & 13.09 \\
Fitted Gaussian & 4.33 & 4.32 & 3.85 \\
Affine E, standard & 283.33 & 285.82 & 14.20 \\
Affine E, fitted & 34.06 & 34.08 & 8.79 \\
Affine H, standard & 150.04 & 152.28 & 14.18 \\
Affine H, fitted & 161.74 & 161.91 & 12.31 \\
\bottomrule
\end{tabular}
\end{table}

\paragraph{Estimation.}
For each of the eight datasets we draw two independent batches of $2^{17}$ points from the fixed importance proposal used to train the Gaussian controls. The draws are new and the fits remain fixed. We use self-normalized importance weights inside the evaluation box and estimate the box normalizer in each batch. The same points and weights evaluate both densities and all six controls. We average the two estimates per dataset before taking medians. Across the 16 batches the minimum effective sample size exceeds 100,000. The largest absolute discrepancy between a batch log normalizer and the mean of the two reference estimates is below $0.0025$.

\paragraph{Interpretation.}
The largest change in median KL occurs for ordinary Laplace, from 374.42 to 13.09 nat on the paired draws. For the fitted Gaussian the change is smaller, from 4.32 to 3.85 nat. The smallest defended estimate across the individual batches and fits is above one nat. The prior substantially affects the size of some errors, but the fitted Gaussian remains far above the $0.005$-nat tolerance. This sensitivity analysis supplies point estimates only. It does not reclassify the inconclusive dataset or change any predictive decision.

\paragraph{A Gaussian fitted by moment matching.}
Equation~\eqref{eq:gaussianprojection} suggests a useful check. Among unrestricted Gaussians, the one with the target mean and covariance minimizes forward KL. We estimated these moments from the same $2^{18}$ weighted training draws used for the first cohort's global mixture, after folding the sign. We regularized the covariance, folded the fitted Gaussian and added the prior component of weight $10^{-6}$. The projection identity motivates this control. It does not imply optimality after folding and adding the prior.

On the seven datasets in Table~\ref{tab:sensitivity}, the median KL of this approximation was $2.3404$ nat, compared with $0.00113$ for ATL. Across all eight datasets the median for the moment fit was $2.3679$ nat. Each of the eight paired numerical intervals for the difference in KL favored ATL. These estimates come from a separate evaluation of the first cohort. The paired sensitivity analysis above uses different draws.

\clearpage
\section{Classical Laplace as a special case}
\label{app:classical}

\begin{proof}[Proof of Proposition~\ref{prop:laplace}]
Let $U_2$ be the second-order Taylor polynomial of $U$ at $\hat\theta$. In the coordinates of Proposition~\ref{prop:laplace}, the displacement from the mode is $es+Bz$. The gradient vanishes at the mode. Since $Q$ is orthogonal, its absolute Jacobian determinant is one. Completing the square in $z$ gives
\begin{align*}
 2\big[U_2(s,z)-U(\hat\theta)\big]
 &=as^2+2s b^\top z+z^\top C z\\
 &=(z+C^{-1}bs)^\top C(z+C^{-1}bs)+\lambda s^2.
\end{align*}
Positive definiteness gives $C\succ0$ and $\lambda>0$ by the Schur complement. At fixed $s$, the first term determines the conditional Gaussian. Integrating $e^{-U_2}$ over $z$ gives
\[
 M_L(s)=e^{-U(\hat\theta)}(2\pi)^{d/2}(\det C)^{-1/2}e^{-\lambda s^2/2}.
\]
Normalizing over $s$ and within each section gives
\begin{equation}
 \widehat\rho_L(s)=\Normal(s;0,\lambda^{-1}),\qquad
 g_L(z\given s)=\Normal(z;-C^{-1}bs,C^{-1}).
 \label{eq:lapfact}
\end{equation}
Since $\det H=\lambda\det C$, the two normalizing constants combine to give
\[
 \widehat\rho_L(s)g_L(z\given s)=
 \frac{\sqrt{\det H}}{(2\pi)^{(d+1)/2}}
 \exp\!\left[-\tfrac12(\theta-\hat\theta)^\top H(\theta-\hat\theta)\right].
\]
This is the classical Laplace density. The same conditional law follows from the usual Gaussian conditioning formulas. With $\Sigma=(Q^\top HQ)^{-1}$ partitioned like $Q^\top HQ$, block inversion gives $\Sigma_{SS}=\lambda^{-1}$, $\Sigma_{ZS}=-C^{-1}b\,\lambda^{-1}$ and $\Sigma_{ZZ}=C^{-1}+C^{-1}bb^\top C^{-1}\lambda^{-1}$. Hence $\Sigma_{ZS}\Sigma_{SS}^{-1}s=-C^{-1}bs$ and $\Sigma_{ZZ}-\Sigma_{ZS}\Sigma_{SS}^{-1}\Sigma_{SZ}=C^{-1}$, the Schur complement.
\end{proof}

\begin{proof}[Proof of Corollary~\ref{cor:linear}]
Fix $s$ and vary only $z$. The conditional negative log density differs from $U_2(s,z)$ by a term independent of $z$. Its gradient and Hessian are
\[
 \nabla_z U_2(s,z)=Cz+bs,\qquad \nabla_z^2 U_2(s,z)=C.
\]
The unique minimizer solves $Cz=-bs$. The conditional Gaussian has its mean at this point and covariance $C^{-1}$. Hence
\[
 \mu_L(s)=-C^{-1}bs,\qquad
 \gamma_L(s)=\E_L[\theta\mid S=s]=\hat\theta+es+B\mu_L(s)
 =\hat\theta+(e-BC^{-1}b)s.
\]
Both $\mu_L''(s)$ and $\gamma_L''(s)$ vanish. The coupling $b=B^\top He$ can tilt the line even though $B^\top e=0$. Moving the origin away from the mode makes the conditional mean affine.
\end{proof}

\paragraph{How ATL relaxes the restriction.}
For the tubular core with Gaussian components on $\mathbb R^d$, the corresponding center is
\[
 \gamma_{\rm ATL}(s)=\hat\theta+es+B\mu_{\rm ATL}(s),\qquad
 \mu_{\rm ATL}(s)=\sum_{j=1}^K\omega_j(s)\mu_j(s).
\]
Where the second derivative exists, $\gamma_{\rm ATL}''(s)=B\mu_{\rm ATL}''(s)$. For a finite grid, compare the slopes directly. With one component and linear interpolation, the mean on $[s_i,s_{i+1}]$ has slope
\[
 d_i=\frac{\mu_{\rm ATL}(s_{i+1})-\mu_{\rm ATL}(s_i)}{s_{i+1}-s_i}.
\]
Classical Laplace gives $d_i=-C^{-1}b$ on every interval. ATL fits the means at the knots without imposing this constraint. If $d_i\ne d_{i-1}$, the center path changes direction at $s_i$ because its one-sided derivatives are $e+Bd_{i-1}$ and $e+Bd_i$. The path can therefore bend at the knots even though its second derivative vanishes inside every interval.

\paragraph{Scope of the result.}
The posterior itself need not be Gaussian. The choice to approximate $U$ by $U_2$ is what gives classical Laplace. For this quadratic model, fitting a single Gaussian by exact conditional moments recovers $g_L$ at every $s$, because the conditional is already Gaussian. Using the analytic marginal $\widehat\rho_L$ on the full line then recovers the joint law without interpolation or an added prior component.

Our experiments integrate the collapsed target, use a finite grid and add the prior term in Eq.~\eqref{eq:prior}. Setting $K=1$ there still permits a non-Gaussian marginal, a nonlinear conditional mean and a varying conditional covariance. Applying Laplace after integrating out parameters can also give a different law from applying it in the original parameter space.

\section{Further related work}
\label{app:related}

\paragraph{Singular models and symmetries.}
Neural networks are singular statistical models: their parameters are not locally identifiable, and the asymptotic arguments behind Laplace and the Bernstein--von Mises theorem do not apply \citep{watanabe2009,wei2023singular}. Weight-space symmetries create discrete and continuous non-identifiabilities that complicate the posterior and bias unimodal variational approximations \citep{kurle2022invariances,gelberg2024symmetries,laurent2024symmetry}. Along non-identifiable directions the posterior keeps the prior as data grow \citep{rugamer2026epistemic}, and in overparametrized networks the posterior spreads weights over manifolds of equal probability in a way that follows the prior \citep{kobialka2026priors}. These works explain why the mass along such directions need not be Gaussian. We measure what that costs a Laplace approximation: in the first network, the longitudinal term alone of each Gaussian marginal of $w$ we tested exceeded the tolerance on every target (Table~\ref{tab:longitudinal}).

\paragraph{Geometric Gaussian approximations.}
A Gaussian pushed forward through a suitable diffeomorphism or Riemannian exponential map can represent any distribution \citep{dacosta2025geometric}. Riemannian Laplace instead fixes the metric in advance \citep{bergamin2023,yu2024}, and with a prescribed Fisher metric the transported Gaussian can stay at a positive Wasserstein distance from the posterior even when its base point, mean and covariance are free \citep{davidGeometry}. Our results measure, for Laplace-type Gaussians in small networks, how much error lies in the mass along the ridge and how much in the shape across it.

\paragraph{Corrections to Laplace's shape.}
Skew corrections add a third-order term to the Laplace density and provably improve its accuracy in regular models \citep{katsevich2023skew,durante2024skewed}. Normalizing flows can refine a Laplace approximation of a network's posterior \citep{kristiadi2022refinement}. These corrections act on the whole Gaussian. Equation~\eqref{eq:chain} separates the part of the error they would need to remove along the ridge from the part across it.

\paragraph{Predictive and posterior accuracy.}
Predictive scores need not track posterior error. \citet{yao2019quality} found that predictive and posterior quality need not agree for Bayesian neural networks, and \citet{deshpande2024testll} showed that a higher test log-likelihood need not mean a better posterior approximation. Our checks point the same way: on the first network, every law that passed prediction but missed the posterior criterion scored below $0.039$ nat (Appendix~\ref{app:twobytwo}).

\paragraph{Mixtures for marginal posteriors.}
For a low-dimensional target with a high-dimensional nuisance parameter, the marginal posterior can be approximated by a Gaussian mixture whose accuracy depends only on the target dimension \citep{spokoiny2023mixed}. ATL also fits Gaussian mixtures to a low-dimensional law, but to the conditional within each section, with the marginal of $w$ taken from integration.

\end{document}